\def\ssProjectURL{https://sjauhri.github.io/simsure/}   %

\documentclass[10pt,twocolumn,letterpaper]{article}
\usepackage[T1]{fontenc} %

\usepackage[pagenumbers]{cvpr}

\usepackage{booktabs}
\usepackage{colortbl}
\usepackage{multirow}
\usepackage{enumitem}
\usepackage{comment}
\usepackage{xspace}
\definecolor{accent}{HTML}{166534}
\definecolor{accentsoft}{HTML}{E7F4EC}
\definecolor{good}{HTML}{166534}
\definecolor{bad}{HTML}{8B1A2B}
\definecolor{absent}{HTML}{9A9A9A}
\definecolor{ph}{HTML}{ABABAB}

\newcommand{\oursrow}{\rowcolor{accentsoft}}

\newcommand{\simsure}{SimSure\xspace}

\newcommand{\ssdata}{SimSure-100K Dataset\xspace}
\newcommand{\ssdatashort}{SimSure-100K\xspace}
\newcommand{\iafname}{Articulation Field\xspace}
\newcommand{\lcfname}{Collider Field\xspace}
\newcommand{\ssg}{\textcolor{accent}{SimSure-100K}}
\newcommand{\ssgen}{Our 3D generative model\xspace}

\makeatletter
\renewcommand\paragraph{\@startsection{paragraph}{4}{\z@}{1.2ex \@plus .3ex \@minus .2ex}{-1em}{\normalfont\normalsize\bfseries}}
\makeatother
\newif\ifrqbold
\rqboldtrue
\newcommand{\rquestion}[1]{\ifrqbold\paragraph{#1}\else\par\noindent #1\fi}

\makeatletter
\newcommand{\supref}[1]{\@ifundefined{r@#1}{the supplementary material}{\cref{#1}}}
\makeatother

\definecolor{cvprblue}{rgb}{0.21,0.49,0.74}
\usepackage{xr}   %
\usepackage[pagebackref,breaklinks,colorlinks,allcolors=cvprblue]{hyperref}

  \newcommand{\ssWebLink}{\begingroup\urlstyle{same}\url{\ssProjectURL}\endgroup}   %

\def\confName{CVPR}
\def\confYear{2027}

\title{\simsure: Towards Behavior Guarantees for Interactive 3D Assets}

\author{Snehal Jauhri \quad Katharina Schmid \quad Matthias Nie{\ss}ner \quad Angela Dai\\
Technical University of Munich\\
{\small\url{\ssProjectURL}}   %
}

\begin{document}

\twocolumn[{\renewcommand\twocolumn[1][]{#1}%
\maketitle
\vspace{-2.2em}
\begin{center}
  \includegraphics[width=\textwidth]{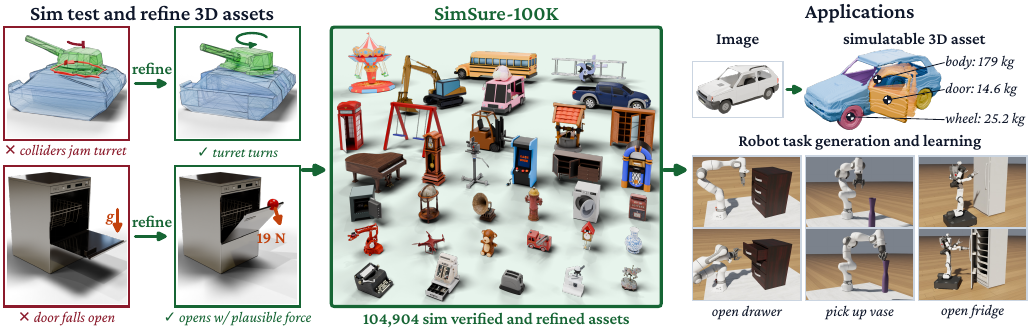}
  \vspace{-9pt}   %
  \captionof{figure}{\textbf{\simsure} converts merely visually plausible 3D assets into assets that are also  physically functional in simulation. It tests each asset against a behavior specification and provides refinements to repair them. \emph{Left:} two failed tests and their refinement. Overlapping colliders (red) jam the toy tank's turret, and the dishwasher door falls open on its own under gravity. After refinement, the turret turns, and the door opens only when pulled with a plausible force. \emph{Middle:} a sample of the \ssdatashort dataset, 104{,}904 verified assets with colliders, masses, and interaction profiles. \emph{Right:} two applications: simulatable 3D assets from a single image, and robot task generation and learning with SimSure objects chosen by their measured interaction profile.}
  \label{fig:teaser}
\end{center}
\vspace{0.6em}
}]

\begin{abstract}
Large 3D datasets have transformed 3D vision and graphics, making it possible to train models that produce assets with high visual fidelity.
However, visually convincing assets can fail under simulated interaction: a cabinet may tip over when its door is pulled, or its door may swing open by itself.
We present \simsure, a method that tests how 3D assets behave in simulation and automatically refines those that fail.
At its core is a behavior specification that defines the properties and interactions an asset must support, such as a stable rest pose and joints that stay shut at rest but open under a plausible force.
Each failed test triggers a targeted refinement of the asset's joints, colliders, rest pose or mass.
Across eight public 3D datasets totaling 145K assets, only 36\% pass simulation verification.
\simsure raises this to 80\%, with large gains even on datasets released as simulation-ready, and yields \ssdatashort, a dataset of 100K verified assets, each with joints, masses, materials, colliders and an interaction profile.
We show its value in two applications.
An image-to-3D model trained on \ssdatashort generates articulated assets with joints, colliders, and per-part masses and materials. It roughly doubles the joint accuracy of the best prior method, and many more of its assets pass our tests with the colliders it predicts.
Moreover, for robot task generation, selecting assets by their interaction profiles greatly improves the success rate of trained policies.
\end{abstract}
\vspace{-10pt}

\section{Introduction}
\label{sec:intro}

\begin{figure*}[t]
  \centering
  \includegraphics[width=\textwidth]{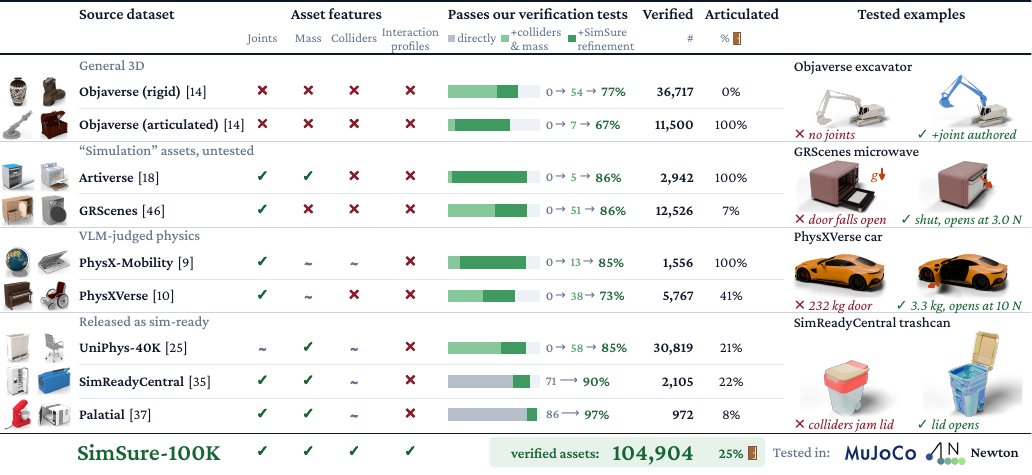}   %
  \vspace{0.5pt}   %
  \caption{\textbf{The \ssdatashort dataset}: 104{,}904 simulation-verified 3D assets, tested in MuJoCo and Newton simulators, each released with colliders, masses, and an interaction profile. Rows show public 3D datasets before and after \simsure refinement of their assets. The source datasets do not provide per-asset interaction profiles, and most do not provide colliders separate from their visual meshes. Bars show the percentage of assets that pass our verification tests as released (grey), after adding automatically estimated 
  colliders and masses (light green), and after full \simsure refinement (green).}
  \label{fig:datasets}
\vspace{-8pt}   %
\end{figure*}

Interactive 3D assets are essential for robotics, embodied AI, games, and AR/VR. Recent 3D generative models~\cite{trellis,trellis2,hunyuan3d21} and large asset collections now provide assets with compelling appearance and geometry. However, an asset that looks right does not necessarily behave physically. A cabinet may look realistic and yet tip over when its door is pulled, jam because its door collides with its own body, or swing open by itself under gravity.

Existing work prepares assets for simulation in two ways. The first augments 3D assets with physical annotations, such as joints, materials, and mass, by labeling datasets~\cite{physx3d,artiverse} and predicting them with trained models~\cite{physxomni,physforge,physx_anything}, typically judged by a vision-language model on rendered videos~\cite{physxomni}. The second relies on hand-built simulation assets and file standards~\cite{nvidia_simready,behavior1k,robocasa}, which are costly to create and very difficult to scale to the variety of public 3D data. 
Additionally, a notable challenge is the systematic testing and repairing of asset behavior. 
Simulators compute contact not on the visual mesh but on separate collision geometry, or \emph{colliders}, typically a convex decomposition of the mesh. A plausible joint may be blocked by its colliders, and plausible masses may still let a door fall open on its own. Resolving such failures requires changing the asset itself and updating its colliders, rest pose, joints, or physical parameters.

\begin{figure*}[t]
  \centering
  \includegraphics[width=\textwidth]{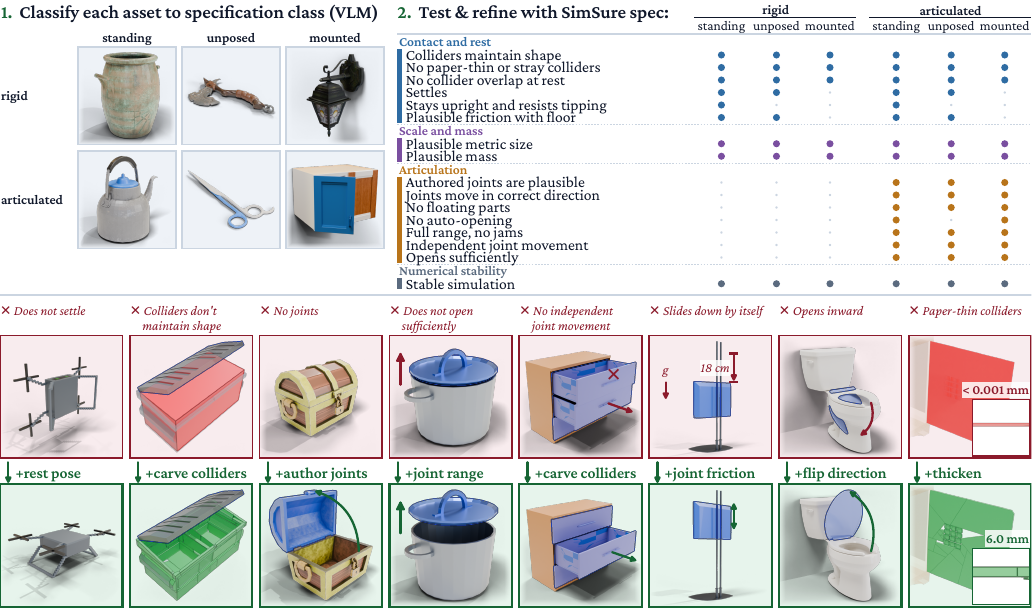}
  \vspace{0.5pt}   %
  \caption{\textbf{\simsure testing and refinement.} (1) A VLM assigns each asset a specification class, based on estimated rest type and if it is rigid or articulated. (2) \simsure specification tests shown by specification class. An asset passes when it passes every test of its class. The full specification and its details are in the supplementary material. Lower panel: example refinements. Top: identified failures from tests. 
  Bottom: the refinement and refined asset that passes the tests. Moving parts are highlighted in blue, and arrows denote part motion.}
  \label{fig:spec}
\vspace{-8pt}   %
\end{figure*}

This work investigates how rigid and articulated 3D assets from any source can be tested and made to behave correctly in simulation, at the scale of public datasets. \simsure defines a unified behavior specification as the basis for both verification and refinement. Each asset is assigned a specification class by how it rests (standing, unposed, or mounted) and whether it has moving parts, which decides the behavior tests that apply (\cref{fig:spec}). We run the tests in physics simulators and judge each from the numerical simulation trace, and they also yield an \emph{interaction profile} of each asset, such as the force to open a door and its mass. When an asset fails, \simsure applies a targeted refinement, such as adding joint friction, re-collidering a moving part clear of the body, or computing a stable rest pose, and tests it again.

Using \simsure, we build \ssdatashort, a dataset of 100K verified rigid and articulated assets from eight public 3D datasets with 145K assets, to be released publicly. After adding colliders and masses, only 36\% of the source assets pass our tests, and only 7.5\% of the articulated ones. Refinement raises this to 80\% and 74\%, with large gains even on datasets released as simulation-ready.

We demonstrate the value of \ssdatashort in two applications. First, we address the challenging task of generating simulation-ready articulated assets from a single image. Our image-to-3D model trained on \ssdatashort predicts joints, colliders, and per-part masses and materials along with the shape. It roughly doubles the joint accuracy of the best prior method, and many more of its assets pass our tests with its predicted colliders. Second, we generate robot tasks by matching objects to a robot and a task through their interaction profiles. Compared with selecting objects by category, this makes 86\% of generated tasks feasible on average and roughly doubles the success rate of trained policies.

\noindent
Our contributions are:
\begin{itemize}
\item A unified behavior specification for 3D assets, with simulation-based tests of contact and rest, scale and mass, articulation, and numerical stability.
\item An automated method that applies targeted refinements to colliders, rest pose, joints, and physical parameters, and re-verifies the asset.
\item \ssdatashort, a dataset of 100K verified rigid and articulated assets with interaction profiles.
\item Two applications: an image-to-3D model for simulation-ready articulated assets, and a robot task generator using interaction profiles.
\end{itemize}

\section{Related Work}
\label{sec:related}

\paragraph{Physics-annotated and simulation-ready 3D datasets.}
Several datasets provide physical annotations of 3D assets. PartNet-Mobility~\cite{sapien} provides articulated objects with joints, and PhysX-3D~\cite{physx3d}, PhysXVerse~\cite{physxomni} and Artiverse~\cite{artiverse} add materials, masses and other physical attributes. They provide a valuable basis for simulation, but are evaluated with vision-language model judges or kinematic joint replay rather than physical simulation.
On the other hand, simulation frameworks for embodied AI provide carefully curated asset sets that work well within their own engines and tasks~\cite{behavior1k,maniskill3,robocasa}. %
MolmoSpaces~\cite{molmospaces} filters its objects with scene-level simulation checks, %
while ManiTwin~\cite{manitwin} generates 100K tabletop objects from images and checks their manipulation proposals in simulation. 
NVIDIA SimReady~\cite{nvidia_simready} takes a further step, providing an industry standard for simulation assets in USD  
and a runtime benchmark in Isaac Sim~\cite{simready_benchmark}, but its specification focuses more on file standards with limited behavioral test coverage.
Commercial methods report physics metrics for generated assets~\cite{moonlake_3dagent}, focused on property coverage rather than behavior in simulation.
\simsure combines a behavior specification with simulation tests and targeted refinements, improving even assets released as simulation-ready.

\paragraph{Simulation in the loop for 3D assets.}
Using simulation to verify and refine 3D assets at scale remains largely unexplored. Concurrent work has started to add simulation feedback to agentic 3D generation. Artisan~\cite{artisan} screens agent-generated articulated objects for collisions and tipping, and GATOR~\cite{gator} refines generated objects with an agent by comparing render similarities. At the scene level, PAT3D~\cite{pat3d} settles generated scenes with a differentiable rigid-body simulator so that objects rest stably, and SceneSmith~\cite{scenesmith} uses LLM agents to author scenes from asset libraries and checks them for collisions and stability. These works demonstrate the value of simulation feedback, but with tailored tests for a limited set of physical requirements for the assets or scenes being produced. %
\simsure brings this idea to existing assets at dataset scale, using every failed test to guide a targeted refinement.

\paragraph{Image-to-3D and articulated object generation.}
Image-to-3D models have progressed remarkably, from generating shape and appearance~\cite{trellis,trellis2,hunyuan3d21} to generating objects as separate parts~\cite{omnipart,partcrafter,partpacker}, and recently to predicting joints and physical properties along with the parts~\cite{physforge,physxomni,physx_anything,uniphysgen}. A rich body of work also predicts the articulation of objects from images or meshes and writes the result as a URDF or as code that can be imported into a simulator~\cite{urdformer,articulate_anything,real2code,articraft,urdf_anything,urdf_anything_plus,singapo,meshart,instruct_particulate}. These methods make articulated assets much easier to create, but importability does not guarantee correct behavior. They are mainly evaluated on geometry and joint accuracy and largely do not generate colliders, so whether their assets behave as intended remains untested. We build on this line of work with a model that is trained only on verified assets, predicts its own colliders together with joints and per-part masses and materials, and is finally evaluated by testing its outputs in simulation.

\paragraph{Robot task generation.}
Generative simulation and automated data generation have greatly scaled up robot learning~\cite{robogen,mimicgen}. Simulation frameworks and data engines provide large, carefully prepared asset sets~\cite{behavior1k,robocasa,molmospaces,molmobot}, and task generators select assets by category or appearance~\cite{acdc,simfoundry,holodeck,taskverse2026}. %
Category and appearance, however, do not reveal whether a robot can actually use an object, for example, whether it can pull a given door open. Our task generator therefore selects objects from \ssdatashort by their measured interaction profiles, so that the chosen objects match the robot and the task. This makes far more of the generated tasks feasible and yields more demonstrations for the same simulation budget.

\section{\simsure}
\label{sec:simsure}

\simsure consists of a behavior specification, behavior tests that evaluate assets against it in simulation, and refinements that repair failing assets (\cref{fig:spec}).

\subsection{Behavior specification}
\label{sec:spec}

The specification describes how an asset must behave in a physics simulator. It is independent of the file format and the simulator, and all tests use standard timestep and solver settings without per-asset tuning.

\paragraph{Specification classes.}
\label{sec:profiles}
An asset's expected behavior depends on its type. A mug on a table must settle and not tip over, whereas a mounted wall cabinet cannot tip, but its doors must stay shut and open under a reasonable force. We therefore assign each asset a \emph{specification class} along two axes: its rest type (standing, unposed, or mounted) and its movement type (rigid or articulated). The specification covers rigid bodies and articulated objects whose parts are rigid, and does not yet cover soft or deformable objects. An unposed asset is a loose object, such as a knife, that rests in its most stable pose. A vision-language model assigns the rest type from renders, and the movement type from the asset's joints in its URDF, MJCF or USD file. Assets modeled as a single rigid piece in a category that could articulate get their joints authored first (\cref{sec:authoring}).
Each of the six classes adds specific tests to a core test set (\cref{fig:spec}).

\paragraph{Behavior tests.}
\label{sec:verifier}
The tests fall into four groups (\cref{fig:spec}, panel 2). \emph{Contact and rest} requires usable colliders (typically shape-preserving convex decompositions) and the asset to settle to rest and resist tipping if it is expected to stay upright. \emph{Scale and mass} requires a plausible metric size and mass. \emph{Articulation} requires that parts stay shut by themselves and open in the correct direction through their full range under a plausible force, and that each joint moves a part that plausibly moves in reality. \emph{Numerical stability} requires that the simulation neither jitters nor blows up. An asset is verified when it passes every test of its class.

Tests are of three types. \emph{Static} tests compare quantities read from the asset, such as collider overlap and mass, with thresholds. \emph{Dynamic} tests simulate the asset in MuJoCo~\cite{mujoco} and Newton~\cite{newton}, in the scene its class implies, and judge failure from the numerical simulation trace, \ie the poses, velocities and joint positions recorded during the rollout. For example, a door fails to stay shut when its joint position drifts with no force applied, and an asset tips over when its tilt exceeds a threshold. \emph{Plausibility} tests ask vision-language models whether each joint moves a part that plausibly moves in reality, for sources whose joints are not pre-validated. All tests and thresholds are provided in \supref{sec:supp_checks}.

\paragraph{Interaction profiles.}
The tests also yield an \emph{interaction profile} for each asset, such as the force to open each part, handle positions, joint ranges and mass. It shows whether a robot can, e.g., open a door or lift an object, and guides object selection for robot tasks (\cref{sec:app_task}).

\subsection{Refinement}
\label{sec:makesimsure}
\label{sec:cost}

When an asset fails a test, \simsure applies a refinement aimed at the cause of the failure and tests the asset again (\cref{fig:spec}, lower panel). The most common cause is that a source asset has no explicit colliders or masses, so \simsure first adds them to every asset that lacks them. Each part gets colliders from a CoACD~\cite{coacd} convex decomposition and a material class, such as wood, metal or glass, which we author for parts without one. The material's density times the part's volume gives the part's mass, and the material also sets its contact friction. The second stage targets the remaining failures. A drawer blocked by the body has its colliders carved clear of the body. A lid that falls open under its own weight gets more joint friction. An asset that tips over gets a stable rest pose. A joint that opens the wrong way or too far gets its direction or range corrected. All parameters stay within plausible physical bounds that scale with the asset, for example with the mass of a moving part, so the heavy hatch of a large tank may need a correspondingly larger force to open, whereas a small drawer must open under a light pull. Each refinement is detailed in \supref{sec:supp_refine}.

\paragraph{Joint authoring.}
\label{sec:authoring}
Many source assets, such as those from Objaverse~\cite{objaverse}, include categories that could articulate, such as cabinets and appliances, but are modeled as a single rigid piece. For these, \simsure authors the missing joints with an agentic pipeline. A vision-language model agent proposes joints, calls geometric tools that suggest axes and pivots, and revises its proposals based on our behavior tests. A second model then reviews every joint's plausibility. The agent and the review are detailed in \supref{sec:supp_authoring}.

\makeatletter\global\@topnum=\@ne\makeatother
\begin{table}[t]
\centering
\footnotesize
\caption{\textbf{Comparison to other simulation benchmarks.} Our behavior tests achieve significantly higher precision, measured against a reference of simulator measurements and human verdicts (from renders and simulation traces) on 200 assets. 
PhysX-Bench uses a VLM judge, evaluated with various different VLMs.
}
\label{tab:specs}
\begin{tabular}{@{}l ccc@{}}
\toprule
\textbf{Method} & Precision$\uparrow$ & Recall$\uparrow$ & F1$\uparrow$ \\
\midrule
PhysX-Bench~\cite{physxomni}, Qwen3.8 & 48 & 51 & 50 \\
PhysX-Bench~\cite{physxomni}, Opus~5.5 & 49 & 72 & 58 \\
PhysX-Bench~\cite{physxomni}, GPT 6 Astra & 50 & 52 & 51 \\
NVIDIA SimReady Specification~\cite{nvidia_simready,simready_benchmark} & 51 & 48 & 49 \\
\oursrow Ours & \textbf{88} & \textbf{96} & \textbf{92} \\
\bottomrule
\end{tabular}
\end{table}

\begin{figure}[t]
  \centering
  \includegraphics[width=\linewidth,trim=0 2.5pt 0 0,clip]{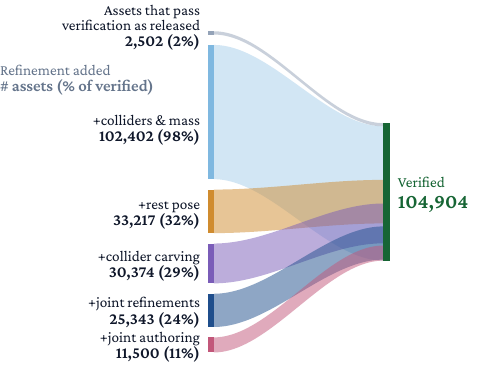}   %
  \vspace{0.5pt}   %
  \caption{\textbf{Impact of \simsure asset refinements}, shown for a subset of our most important refinements. Each colored bar on the left counts the verified assets that a refinement was applied to (every asset gets multiple refinements). Only 2{,}502 assets, from SimReadyCentral and Palatial, pass verification as released. All others need authored colliders, plausible mass, and other refinements.}
  \label{fig:ladder}
\end{figure}

\subsection{\ssdata}
\label{sec:dataset}

We run \simsure over eight public 3D datasets (\cref{fig:datasets}). They fall into four groups, general 3D assets without physics (Objaverse~\cite{objaverse}), assets made for simulation but not tested in it (Artiverse~\cite{artiverse} and GRScenes~\cite{grutopia}), datasets whose physics annotations are judged by vision-language models (PhysX-Mobility~\cite{physx_anything} and PhysXVerse~\cite{physxomni}), and libraries released as simulation-ready (UniPhys-40K~\cite{uniphysgen}, SimReadyCentral~\cite{nvidia_simready} and Palatial~\cite{palatial_nv}). Of the 145{,}316 source assets, 104{,}904 pass the specification after refinement, with replicas across sources removed. They form the \ssdata, which will be released at \ssWebLink. It also contains 26{,}076 articulated assets with 45{,}020 movable joints. Dataset split by categories, sources, and specification classes is provided in \supref{sec:supp_dataset}.

\paragraph{Usability and extendability.}
Every asset in \ssdatashort is released with its joints, masses, materials, and colliders in two formats, as an MJCF model for MuJoCo and as a USD model for Newton. The verdicts carry over between simulators, as 97\% of the refined assets that pass in MuJoCo also pass in Newton, and we use the MuJoCo verdict for the release. Each asset also comes with its test results and interaction profile, so users can select assets by how they behave, for example by the force needed to open a door, and not only by category or appearance. The dataset is also extendable. Our conversion tool brings assets from different source formats into one common simulation model, so a new source only needs a small importer, after which the same behavior tests and refinements apply unchanged.

\begin{figure*}[t]
  \centering
  \includegraphics[width=\textwidth]{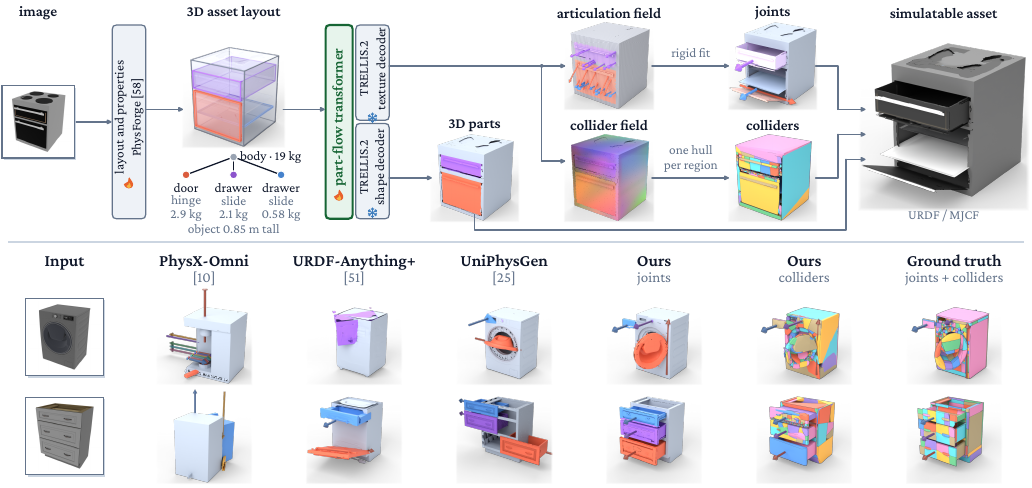}
  \caption{\textbf{\ssgen and qualitative results.} \emph{Top:} From an input image, we first predict the layout and the physical properties of each part (Stage~1). Then, Stage~2 generates each part's shape together with the \iafname and the \lcfname, which give the joints and colliders. \emph{Bottom:} qualitative results with objects opened along the predicted joints. UniPhysGen uses ground-truth parts. We also visualize ours and the ground truth with colliders, one color per convex collider, and the baselines only as meshes, since they predict no colliders.}
  \label{fig:gen}
\end{figure*}

\section{Experiments}
\label{sec:experiments}
\label{sec:applications}

We first validate our specification against prior benchmarks and evaluate our behavior tests and refinements on eight public 3D datasets (\cref{sec:exp_specs}). We then use \ssdatashort to train an image-to-3D model that generates simulation-ready articulated assets (\cref{sec:app_gen}), and to generate robot tasks and train policies using interaction profiles (\cref{sec:app_task}).

\subsection{Verification and refinement}
\label{sec:exp_specs}
\label{sec:exp_datasets}
\label{sec:exp_repairs}

\rquestion{Is our specification more accurate than existing benchmarks?}
We compare our specification with two existing benchmarks for simulation readiness. NVIDIA's SimReady benchmark~\cite{simready_benchmark} tests stability under drops, sliding on a slope, and driven joint motion. PhysX-Bench~\cite{physxomni}, the benchmark of the PhysX family of datasets~\cite{physx3d,physx_anything}, asks a vision-language model to score rendered videos, whose joints move frame by frame without physics. We run both on the same assets after adding basic colliders and masses, SimReady in Newton~\cite{newton} and PhysX-Bench with three vision-language models. On 200 assets labeled by a human from renders and simulation traces, our verdict reaches 88\% precision, against 48--51\% for the other benchmarks, with 96\% recall (\cref{tab:specs}; protocol in \supref{sec:supp_specs}). Precision matters most, since a false pass releases an asset that breaks in simulation.
Both benchmarks use far lighter specifications, so they miss failures that our tests catch. Half of the assets that pass SimReady fail ours, mostly because joints open by themselves or jam. With gravity off during its joint test, SimReady cannot catch a lid that falls open under its own weight. The PhysX-Bench score separates our passing and failing assets no better than chance (AUC 0.52--0.56), as videos hide defects such as colliders that block a joint.

\begin{table*}[t]
\centering
\footnotesize
\setlength{\tabcolsep}{2.8pt}
\caption{\textbf{Results of image-to-3D generation of simulatable articulated assets} on 850 test objects. Our model predicts joints far more accurately than prior methods, and many more of its outputs are verified in simulation. \emph{Verified}: outputs that pass our tests with valid colliders and every joint right. Gray: given ground-truth parts as input. --: not predicted by the method. $^*$Our implementation, trained on \ssdatashort. %
}
\label{tab:gen}
\label{tab:gen_sim}
\resizebox{\textwidth}{!}{%
\begin{tabular}{@{}l l c cc cc ccc cc c@{}}
\toprule
 & & & \multicolumn{2}{c}{\textbf{Asset layout}} & \multicolumn{2}{c}{\textbf{Physical properties}} & \multicolumn{3}{c}{\textbf{Shape}} & \multicolumn{2}{c}{\textbf{Joints}} & \textbf{Colliders} \\
\cmidrule(lr){4-5}\cmidrule(lr){6-7}\cmidrule(lr){8-10}\cmidrule(lr){11-12}\cmidrule(l){13-13}
\textbf{Method} & Train data & Input & Box IoU$\uparrow$ & Type$\uparrow$ & Mass err.$\downarrow$ & Material acc.$\uparrow$ & Part F$\uparrow$ & CD$\downarrow$ & Shape F$\uparrow$ & Joint acc.$\uparrow$ & Motion err.$\downarrow$ & Verified (\#)$\uparrow$  \\
\midrule
PhysX-Omni~\cite{physxomni} & PhysX data & %
Image & .28 & .85 & 1.03 & 0.56 & 0.31 & 0.082 & .46 & 0.08 & 0.23 & 50 \\
URDF-Anything+~\cite{urdf_anything_plus} & PartNet + PhysX-3D & Image & .31 & .79 & -- & -- & 0.42 & 0.033 & .81 & 0.01 & 0.24 & 4 \\
PhysForge~\cite{physforge}$^*$ & \ssg & Image & .39 & .62 & 0.66 & 0.59 & 0.55 & 0.030 & .84 & 0.03 & 0.22 & 11 \\
\oursrow Ours & \ssg & Image & \textbf{.53} & \textbf{.88} & \textbf{0.60} & \textbf{0.69} & \textbf{0.57} & \textbf{0.026} & \textbf{.89} & \textbf{0.19} & \textbf{0.16} & \textbf{117} \\
Ours, joint-tokens ablation & \ssg & Image & \textbf{.53} & \textbf{.88} & \textbf{0.60} & \textbf{0.69} & \textbf{0.57} & 0.027 & .88 & 0.16 & 0.17 & 106 \\
Ours, data ablation & UniPhys-40K & Image & .42 & .77 & 0.90 & 0.66 & 0.48 & 0.027 & .83 & 0.05 & 0.22 & 31 \\
\midrule
\textcolor{gray}{UniPhysGen~\cite{uniphysgen}} & \textcolor{gray}{UniPhys-40K} & \textcolor{gray}{+ GT parts} & \textcolor{gray}{GT} & \textcolor{gray}{GT} & \textcolor{gray}{0.56} & \textcolor{gray}{0.43} & \textcolor{gray}{GT} & \textcolor{gray}{GT} & \textcolor{gray}{GT} & \textcolor{gray}{0.07} & \textcolor{gray}{0.28} & \textcolor{gray}{53} \\
\oursrow \textcolor{gray}{Ours} & \textcolor{gray}{\ssg} & \textcolor{gray}{+ GT parts} & \textcolor{gray}{GT} & \textcolor{gray}{GT} & \textcolor{gray}{\textbf{0.55}} & \textcolor{gray}{\textbf{0.74}} & \textcolor{gray}{GT} & \textcolor{gray}{GT} & \textcolor{gray}{GT} & \textcolor{gray}{\textbf{0.65}} & \textcolor{gray}{\textbf{0.05}} & \textcolor{gray}{\textbf{466}} \\
\bottomrule
\end{tabular}}
\vspace{-6pt}   %
\end{table*}

\begin{figure*}[!t]
  \centering
  \includegraphics[width=\textwidth]{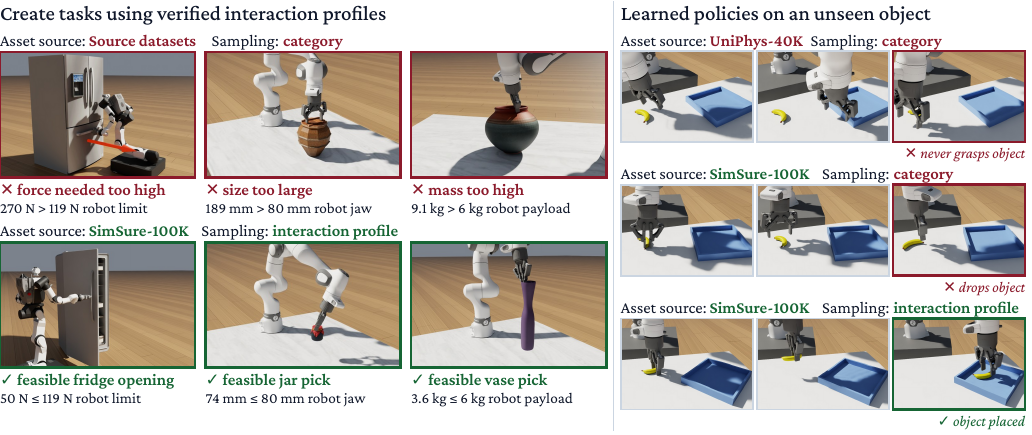}
  \caption{\textbf{Example robot task and demo generation and learned policy rollouts.} \emph{Left:} objects from the source datasets picked by category, \ie any fridge, jar, or vase, against \ssdatashort objects picked by their verified interaction profile (ours). Under each frame, the deciding measured value is shown against the robot's limit. The fridge needs 270\,N to open, more than the RBY1's 119\,N limit. The jar is wider than the Franka's jaw, and the vase is heavier than its payload. \emph{Right:} tabletop pick-and-place policies trained on demonstrations from the same budget for each asset source and sampling, shown on the same unseen test object.}
  \label{fig:taskgen}
\vspace{-8pt}   %
\end{figure*}

\rquestion{How do existing datasets behave, and how much does refinement help?}
\Cref{fig:datasets} shows each source's pass rate as released, after adding colliders and masses, and after all refinements, and \cref{fig:ladder} shows how often each refinement was applied. As released, only 2\% of assets pass, all from the two sources that provide colliders. Colliders and masses alone let 62\% of rigid assets pass, but only 7.5\% of articulated ones, whose parts open by themselves or do not open at all. The targeted refinements close most of this gap. A stable rest pose is needed for a third of the verified assets, and carving colliders clear of moving parts resolves 59\% of the assets whose parts will not open and 75\% of those that open by themselves. Together, the refinements raise articulated assets to 74\%, every source to 67--97\%, and all 145{,}316 assets to 80\% (104{,}904 after removing replicas across sources), at a cost of about 6{,}200 CPU-hours per run over all assets and about 1{,}450 GPU-hours for the vision-language models, including joint authoring. Further results are provided in \supref{sec:supp_refine}.

\subsection{Image-to-3D generation of simulatable assets}
\label{sec:app_gen}

We train a model on \ssdatashort that generates an articulated asset ready for simulation from a single image (\cref{fig:gen}). It follows the two-stage design of PhysForge~\cite{physforge}, and adds a new joint representation and all outputs needed for simulation, \ie physical properties, joints and colliders. Details are provided in \supref{sec:supp_gen}.

\paragraph{Stage 1: layout and physical properties.}
Following PhysForge, a layout model, a vision-language model~\cite{qwen25vl} fine-tuned with LoRA, predicts each part's 3D bounding box, joint type and parent, drawing on the semantic knowledge of the vision-language model. We extend it to also predict each part's mass and material and the object's height, decode with constraints that guarantee a valid part tree, and condition on the image alone, without PhysForge's 2D part masks.

\paragraph{Stage 2: shape, joints and colliders.}
Our part-flow transformer generates each part inside its box in the latent space of TRELLIS.2~\cite{trellis2}, building on its shape prior as OmniPart~\cite{omnipart} does. Beyond shape, it generates two fields over each part's voxels, which come out of the texture channels of the frozen TRELLIS.2 decoder, so no new decoder is trained. The \emph{\iafname} stores where each surface voxel of a moving part moves when the part opens, and a robust rigid fit over these voxels gives the joint's axis, pivot and range. The \emph{\lcfname}, inspired by~\cite{lcd_fields}, labels each surface voxel with the convex piece it belongs to and how far the collider extends past the surface. We then extract one convex collider per piece by taking the convex hull of its voxels, offset by the stored distance.

\begin{table*}[t]
\centering
\footnotesize
\setlength{\tabcolsep}{2.6pt}
\setlength{\aboverulesep}{0pt}\setlength{\belowrulesep}{0pt}\setlength{\extrarowheight}{1.6pt}  %
\caption{\textbf{Results of robot task and demo generation and the resulting learned policy performance.} Our data and sampling strategy yield more feasible tasks, more demonstrations, and better policies on every task. Each object pool gets the same budget of 300 objects $\times$ 20 expert tries (6{,}000 tries). \emph{Phys.}: share of tasks that are physically feasible for the robot (a grasp exists, the robot reaches it, and the mass is within its payload). \emph{Expert}: expert-doable, the share of the 6{,}000 expert tries that succeed. \emph{Demos}: demonstrations collected (\#) and objects with at least one demo (Obj.). \emph{Grasp}, \emph{Task}: grasp and task success rates of the trained policy on 30 held-out objects.}
\resizebox{\textwidth}{!}{%
\begin{tabular}{@{}ll cccccc|cccccc|cccccc@{}}
\toprule
 & & \multicolumn{6}{c|}{\textbf{Tabletop pick and place (Franka)}} & \multicolumn{6}{c|}{\textbf{Tabletop open (Franka)}} & \multicolumn{6}{c}{\textbf{Mobile open (RBY1)}} \\
\cmidrule(lr){3-8}\cmidrule(lr){9-14}\cmidrule(l){15-20}
 & & \multicolumn{2}{c}{Feasible (\%)} & \multicolumn{2}{c}{Demos} & \multicolumn{2}{c|}{Policy (\%)} & \multicolumn{2}{c}{Feasible (\%)} & \multicolumn{2}{c}{Demos} & \multicolumn{2}{c|}{Policy (\%)} & \multicolumn{2}{c}{Feasible (\%)} & \multicolumn{2}{c}{Demos} & \multicolumn{2}{c}{Policy (\%)} \\
\cmidrule(lr){3-4}\cmidrule(lr){5-6}\cmidrule(lr){7-8}\cmidrule(lr){9-10}\cmidrule(lr){11-12}\cmidrule(lr){13-14}\cmidrule(lr){15-16}\cmidrule(lr){17-18}\cmidrule(l){19-20}
\textbf{Asset source} & \textbf{Sampling} & Phys.$\uparrow$ & Expert$\uparrow$ & \#$\uparrow$ & Obj.$\uparrow$ & Grasp$\uparrow$ & Task$\uparrow$ & Phys.$\uparrow$ & Expert$\uparrow$ & \#$\uparrow$ & Obj.$\uparrow$ & Grasp$\uparrow$ & Task$\uparrow$ & Phys.$\uparrow$ & Expert$\uparrow$ & \#$\uparrow$ & Obj.$\uparrow$ & Grasp$\uparrow$ & Task$\uparrow$ \\
\midrule
UniPhys-40K & Category & 52 & 27 & 1{,}587 & 142 & 38 & 23 & 7 & 7 & 400 & 20 & 86 & 3 & 38 & 16 & 940 & 70 & 9 & 5 \\
\ssdatashort & Category & 79 & 46 & 2{,}758 & 230 & 41 & 23 & 39 & 20 & 1{,}207 & 103 & 86 & 9 & 55 & 17 & 1{,}041 & 80 & 11 & 4 \\
\oursrow \ssdatashort & Interaction profile & \textbf{95} & \textbf{66} & \textbf{3{,}957} & \textbf{269} & \textbf{64} & \textbf{45} & \textbf{64} & \textbf{36} & \textbf{2{,}146} & \textbf{175} & \textbf{93} & \textbf{18} & \textbf{99} & \textbf{38} & \textbf{2{,}270} & \textbf{207} & \textbf{25} & \textbf{11} \\
\bottomrule
\end{tabular}}
\label{tab:taskgen}
\vspace{-10pt}   %
\end{table*}

\paragraph{Test set, metrics and baselines.}
We test on 850 held-out articulated objects from \ssdatashort across 121 categories, with no copy or near copy of any training object. We report layout, physical-property, shape, and joint metrics, where joint accuracy is the share of objects whose every joint is right. We also count verified outputs, which pass our tests with their predicted colliders and every joint right. We compare with PhysX-Omni~\cite{physxomni}, URDF-Anything+~\cite{urdf_anything_plus}, PhysForge~\cite{physforge}, which is not released, so we implement it and train it on \ssdatashort, and UniPhysGen~\cite{uniphysgen}, which requires the ground-truth parts as input. Two ablations replace the \iafname with a joint-token head that regresses each joint directly, or train on UniPhys-40K. Details are provided in \supref{sec:supp_gen_metrics}.

\paragraph{Results.}
Our model is the most accurate on every metric in \cref{tab:gen}, and the \iafname gives the largest gain. From an image alone, our model predicts every joint correctly on more than twice as many objects as the best baseline (19\% against 8\%), and given the ground-truth parts, on nine times as many as UniPhysGen (65\% against 7\%). The joint-token ablation reaches 16\%. Our layout is also more accurate than PhysForge's, whose boxes come from 2D image masks that rarely match the movable parts, and our shapes may gain from the stronger TRELLIS.2 backbone, compared with TRELLIS~\cite{trellis} in PhysForge. The baselines predict no colliders, so MuJoCo builds them from their visual meshes. With our colliders and joints, more than twice as many of our outputs are verified (117 against best 50 from baselines), and nearly nine times as many given the ground-truth parts (466 against 53). Training on UniPhys-40K instead of \ssdatashort lowers the verified outputs from 117 to 31. Since errors compound across stages, absolute success rates on this challenging task leave much room, but our model and \ssdatashort provide a strong starting point for future generators of simulation-ready assets.

\subsection{Robot task generation and policy learning}
\label{sec:app_task}

Task generators typically pick objects by category, so many objects turn out to be unusable only when the robot fails, for example a fridge door that is too heavy to pull or a jar wider than the gripper. Our task generator builds on TaskVerse~\cite{taskverse2026}, which generates robot tasks at scale but picks objects by category. %
Instead, we pick objects by their \simsure interaction profiles (\cref{fig:taskgen}).

\paragraph{Tasks.}
We design three tasks of increasing difficulty: tabletop pick and place and tabletop opening of drawers and cupboards with a Franka arm, and mobile opening of fridges, large cupboards and drawers with an RBY1 mobile manipulator, which requires whole-body motion of the torso, base and arm. We run all tasks in MuJoCo.

\paragraph{Matching objects to robots and tasks.}
Each robot is described by its reach, gripper width, payload and pulling force, and each object by its interaction profile, such as its size, mass, handle position and the force needed to open each part. A matcher keeps an object only if every requirement is within the robot's limits, and orders the kept objects from easy to hard.

\paragraph{Demonstrations, policy training and baselines.}
We collect demonstrations with the expert planners of MolmoBot~\cite{molmobot}, with the same budget of 6{,}000 rollouts (300 objects $\times$ 20 tries) per object pool. We compare objects picked by our matcher with objects drawn by category from UniPhys-40K and from \ssdatashort. On each pool's demonstrations, we train a diffusion policy~\cite{diffusion_policy} with a CLIP~\cite{clip} image encoder and test it on 30 held-out objects. Details are provided in \supref{sec:supp_taskgen}.

\paragraph{Results.}
Our matcher makes 86\% of the tasks physically feasible on average, against 32\% and 58\% for the two category baselines, and the expert also solves more of them (\cref{tab:taskgen}). With the same budget, we thus collect more than twice as many demonstrations on average, which improves policy success on every task (rollouts in \cref{fig:taskgen} and videos at \ssWebLink). For tabletop pick and place, our policy succeeds in 45\% of test episodes, about twice as often as both baselines (23\%). For tabletop opening, it succeeds in 18\%, against 9\% and 3\%, as the gripper often slips off the handle while pulling. Mobile opening is the hardest task, with 11\% against 5\% and 4\%, since the robot must bend its torso and move its base and arm together, for example driving backwards while pulling a fridge door open. Since adding a robot only requires describing it to the matcher and specifying its tasks, the same framework can turn \ssdatashort into feasible tasks and demonstrations for any new robot, opening a path towards robot learning at scale from simulation-verified assets.

\paragraph{Limitations}
\simsure covers rigid and articulated objects but not yet soft or deformable ones (\eg cloth, cables), whose simulation is less standardized and whose behavior specification, \ie required parameters and tests, is yet to be defined. \simsure is a first step in this direction, starting with rigid bodies. Generating simulatable assets from a single image also remains challenging, as errors compound across the layout, shape, joint and collider stages. Further architectural advances are likely needed, with \ssdatashort as a strong starting point.

\section{Conclusion}
\label{sec:conclusion}

We presented \simsure, which tests how 3D assets behave in simulation against a behavior specification and refines the assets that fail. We show that asset behavior must be measured, not assumed, and that most failures in today's datasets can then be fixed, raising the pass rate on 145K assets from 36\% to 80\% (7.5\% to 74\% for articulated ones). Trained on \ssdatashort, our image-to-3D model roughly doubles the joint accuracy of the best prior method, and selecting assets by their interaction profiles greatly improves the success rate of trained robot policies. As 3D data keeps growing, rigorous behavior specification and profiling can turn it into interactive worlds that robots learn from at scale.

\section*{LLM Usage Statement}
LLMs and VLMs are part of the method (\cref{sec:simsure}), where they assign rest types and author and review joints, and serve as baseline judges in our experiments. Under our supervision, we used Claude Code (Opus 5.5, Anthropic) to help write code, figure scripts, and edit paper text from our outlines, which we then revised. We reviewed all LLM-assisted work and take full responsibility for the paper.

\section*{Acknowledgements}
This work is supported by the ERC Starting Grant SpatialSem (101076253). Katharina Schmid is supported by the doctoral fellowship at the Munich Data Science Institute (MDSI). This work was further supported by compute resources from the J\"ulich Supercomputing Centre under project MeshFoundation.

  \clearpage
  \edef\ssArxivPage{\the\value{page}}
  \let\ssMakeTitleSupp\maketitlesupplementary
  \renewcommand\maketitlesupplementary{\setcounter{page}{\ssArxivPage}\ssMakeTitleSupp}
  \setcounter{section}{0}\setcounter{figure}{0}\setcounter{table}{0}
  \renewcommand\thesection{S\arabic{section}}\renewcommand\theHsection{S\arabic{section}}
  \renewcommand\thefigure{S\arabic{figure}}\renewcommand\theHfigure{S\arabic{figure}}
  \renewcommand\thetable{S\arabic{table}}\renewcommand\theHtable{S\arabic{table}}
  \clearpage
\setcounter{page}{1}
\maketitlesupplementary

\section{The \simsure specification}
\label{sec:supp_spec}

\subsection{Specification classes}
\label{sec:supp_classes}
Each asset gets a specification class from two properties (\cref{sec:profiles}). Its movement type, rigid or articulated, comes from the joints in its URDF, MJCF or USD file. Its rest type comes from a vision-language model (Qwen3.8), which sees four renders of the asset in its file pose, with the source's category or name as a hint that the renders overrule. It picks the first support that fits from an ordered list: ceiling, wall, built-in, floor, tabletop, or loose when the object has no designed upright. Floor and tabletop assets are standing, ceiling, wall and built-in assets are mounted, and loose assets are unposed. \emph{Standing} assets rest upright on a floor or a table, such as a chair or a mug. \emph{Unposed} assets have no canonical upright and rest in their most stable pose, such as a knife or a figurine. \emph{Mounted} assets are fixed to a wall, a ceiling or a larger object, such as a wall cabinet or a ceiling lamp, and are welded at their mount in every test.

\subsection{Behavior tests and thresholds}
\label{sec:supp_checks}
\Cref{tab:checks_full} lists every behavior test with a description of how it is run, its pass threshold, and the specification classes it applies to, in the four groups of \cref{fig:spec}. An asset is verified when it passes every test of its class. We also run diagnostic tests, whose results are recorded with each asset but never cause it to fail.

Many thresholds are not one fixed number but depend on the properties of the object, such as its size and the weight of its parts. A fixed number would otherwise pass or fail objects mainly because of their size. For example, a collider overlap of 1\,cm is negligible for a wardrobe but blocks the lid of a small box, so the allowed overlap grows with the object's size $L$, and so does the distance a body may slide while its door is pulled open. Likewise, the force used to open a part is bounded relative to that part's own weight, so a light lid and a heavy fridge door are held to the same standard, and the allowed density depends on the object's size, since small objects such as tools are often denser than large furniture.

Every asset must pass the core tests on colliders, size, mass and numerical stability. Standing and unposed assets must also settle and slip on a ramp within the friction band of their material, unposed assets in their most stable pose. Standing assets must also stay upright and resist tipping. Articulated assets add the tests on joints (no auto-opening for standing and mounted assets) and must open under a bounded effort, with the base held or, for standing and unposed assets, with the base free. Mounted assets are welded at their mount, so the tests of settling, tipping, friction and opening with a free base do not apply to them.

Static tests check the asset without simulating it, such as its colliders, scale, mass and joint tree. Dynamic tests simulate the asset to check settling, tipping, parts that open by themselves, the sweep of each joint and its opening under a bounded effort. Each asset is tested in the scene that its class implies, standing on the floor, lying in its most stable pose, or welded at its mount. Dynamic tests run in MuJoCo at its default 2\,ms timestep: an asset settles for 3\,s, a hands-off test runs 10\,s, and each joint opens over 2.5\,s. When a test fails, it records the reason, for example which two colliders overlap and by how much, together with the simulation trace. The refinement step uses this record to decide which refinement to apply (\cref{sec:supp_refine}). For sources whose joints are not pre-validated, two vision-language models also review each joint (\cref{sec:supp_review}).

\definecolor{sfcontact}{HTML}{2F6CA3}\definecolor{sfmass}{HTML}{7A4FA0}\definecolor{sfartic}{HTML}{B8741A}
\definecolor{sfnum}{HTML}{5B6B7F}\definecolor{sfdiag}{HTML}{94A3B8}
\newcommand{\sY}[1]{\textcolor{sf#1}{\Large$\bullet$}}
\newcommand{\sD}{\textcolor{sfdiag}{\Large$\circ$}}
\newcommand{\sN}{\textcolor{black!20}{$\cdot$}}
\newcommand{\sid}[2]{\textcolor{sf#1}{\textbf{#2}}}
\newcommand{\sgrp}[3]{\multicolumn{9}{@{}l}{\textcolor{sf#1}{\textbf{#2}} #3}}
\newcommand{\scls}[1]{\rotatebox{90}{\scriptsize #1}}
\newcommand{\sst}[1]{\includegraphics[width=0.5cm]{figs/spec_thumbs/#1.png}}
\begin{table*}[!t]
\centering
\footnotesize
\setlength{\tabcolsep}{2.5pt}
\renewcommand{\arraystretch}{0.86}
\caption{\textbf{All behavior tests.} Groups, names and order follow \cref{fig:spec}; dots mark the classes that must pass. $L$: object size (bounding-box diagonal).}
\label{tab:checks_full}
\begin{tabular}{@{}l >{\raggedright\arraybackslash}p{3.3cm} >{\raggedright\arraybackslash}p{9.3cm} *{3}{>{\centering\arraybackslash}p{0.5cm}} @{\hspace{6pt}} *{3}{>{\centering\arraybackslash}p{0.5cm}}@{}}
\toprule
 & & & \multicolumn{3}{c}{rigid} & \multicolumn{3}{c}{articulated} \\
\cmidrule(lr){4-6}\cmidrule(l){7-9}
 & & & \sst{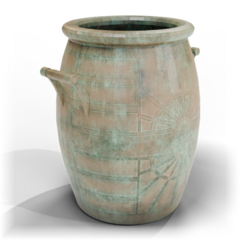} & \sst{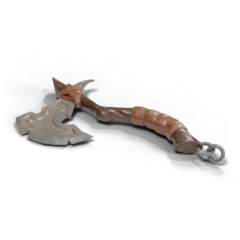} & \sst{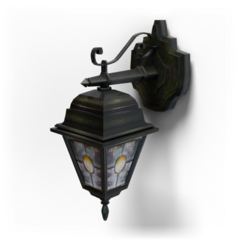} & \sst{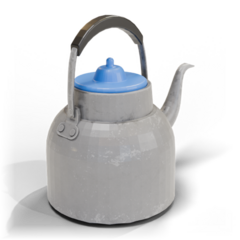} & \sst{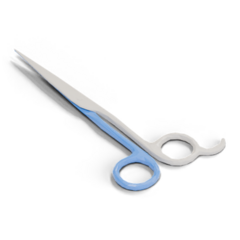} & \sst{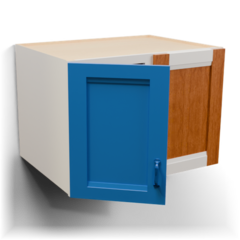} \\
\textbf{ID} & \textbf{Test} & \textbf{Test description and threshold} & \scls{standing} & \scls{unposed} & \scls{mounted} & \scls{standing} & \scls{unposed} & \scls{mounted} \\
\specialrule{\lightrulewidth}{1pt}{1pt}
\sgrp{contact}{Contact and rest}{} \\
\sid{contact}{C1} & Has collision geometry & Static. Convex colliders, separate from the non-colliding visual meshes. & \sY{contact} & \sY{contact} & \sY{contact} & \sY{contact} & \sY{contact} & \sY{contact} \\
\sid{contact}{C2} & Colliders maintain shape & Static. At most 50\% of the cavity a joint exposes lies inside a collider; the body's hull does not swallow handles. & \sY{contact} & \sY{contact} & \sY{contact} & \sY{contact} & \sY{contact} & \sY{contact} \\
\sid{contact}{C3} & No paper-thin or stray colliders & Static. No hull thinner than 0.1\,mm or than $\min(1\,\text{mm}, 0.2\%\,L)$, no duplicate shells, no vertex used only by degenerate faces. & \sY{contact} & \sY{contact} & \sY{contact} & \sY{contact} & \sY{contact} & \sY{contact} \\
\sid{contact}{C4} & No collider overlap at rest & Static. Deepest overlap between two rigidly connected groups at rest $\leq\max(5\,\text{mm}, 2.5\%\,L)$. & \sY{contact} & \sY{contact} & \sY{contact} & \sY{contact} & \sY{contact} & \sY{contact} \\
\sid{contact}{C5} & Settles & Joints pinned, the asset settles on the floor in its test pose (standing: upright, straightened by at most $15^\circ$; unposed: most stable pose) and stays put: lean $<10^\circ$, no sliding or spinning. & \sY{contact} & \sY{contact} & \sN & \sY{contact} & \sY{contact} & \sN \\
\sid{contact}{C6} & Stays upright and resists tipping & Critical tilt angle from the support polygon, confirmed on a gravity ramp: $\geq10^\circ$ on the floor, $\geq5^\circ$ on a table or loose. & \sY{contact} & \sN & \sN & \sY{contact} & \sN & \sN \\
\sid{contact}{C7} & Plausible friction with floor & On the same ramp, the asset starts to slip within its contact's friction-angle band ($\arctan(\mu/\sqrt2)$ to $\arctan\mu$, $\pm5^\circ$). & \sY{contact} & \sY{contact} & \sN & \sY{contact} & \sY{contact} & \sN \\
\specialrule{\lightrulewidth}{1pt}{1pt}
\sgrp{mass}{Scale and mass}{} \\
\sid{mass}{M1} & Plausible metric size & Static. Dimensions in meters match the object class (from the source's declared size where it gives one). & \sY{mass} & \sY{mass} & \sY{mass} & \sY{mass} & \sY{mass} & \sY{mass} \\
\sid{mass}{M2} & Plausible mass & Static. Total and per-part mass consistent with size and material (density capped per part role); visual meshes carry no mass. Bulk density (total mass / visual box volume) between 1\,kg/m$^3$ and a ceiling of 10{,}000\,kg/m$^3$ up to a 0.2\,m box, falling log-linearly to 1{,}000 at 1\,m; no body above twice that ceiling; collider box at most 1.5$\times$ the visual box; at most 4$\times$ the VLM's size estimate in height and longest side. & \sY{mass} & \sY{mass} & \sY{mass} & \sY{mass} & \sY{mass} & \sY{mass} \\
\specialrule{\lightrulewidth}{1pt}{1pt}
\sgrp{artic}{Articulation}{\emph{(per joint, other joints locked at rest)}} \\
\sid{artic}{J1} & Valid joint tree & Static. Moving parts are separate links; one root, no loops. & \sN & \sN & \sN & \sY{artic} & \sY{artic} & \sY{artic} \\
\sid{artic}{J2} & Joint axis and limits fit the part & Static, where the source declares a joint: same type, axis within $15^\circ$, pivot within 10\% of the part's size, range within $20^\circ$ (slide: 10\%). & \sN & \sN & \sN & \sY{artic} & \sY{artic} & \sY{artic} \\
\sid{artic}{J3} & Authored joints are plausible & For sources whose joints are not pre-validated, two VLM judges, blind to the authored joint, review renders of the part swept over its range (\cref{sec:supp_review}). & \sN & \sN & \sN & \sY{artic} & \sY{artic} & \sY{artic} \\
\sid{artic}{J4} & Joints move in correct direction & Static. Swept over its travel, the part does not move into the body: fails if the share of its collider vertices inside the body's hull grows by $>0.25$ and it goes deep (penetration grows $\geq15$\,mm or $\geq2\%$ of the body's size). & \sN & \sN & \sN & \sY{artic} & \sY{artic} & \sY{artic} \\
\sid{artic}{J5} & No floating parts & Every rigidly connected group stays attached to its parent; nothing floats unconstrained. & \sN & \sN & \sN & \sY{artic} & \sY{artic} & \sY{artic} \\
\sid{artic}{J6} & No auto-opening & Hands-off rollout with gravity: a hinge drifts less than $5^\circ$, a slide less than 5\,mm, also when the drift is extrapolated to 60\,s. Wheels and spinners are exempt. & \sN & \sN & \sN & \sY{artic} & \sN & \sY{artic} \\
\sid{artic}{J7} & Full range, no jams & The part swept through its range does not collide with the body (beyond the hinge contact) or the floor. & \sN & \sN & \sN & \sY{artic} & \sY{artic} & \sY{artic} \\
\sid{artic}{J8} & Independent joint movement & Driving one joint does not move the others or the base. & \sN & \sN & \sN & \sY{artic} & \sY{artic} & \sY{artic} \\
\sid{artic}{J9} & Opens sufficiently & Opens to 95\% of its range cleanly (no divergence, penetration growth $\leq15$\,mm, other joints at rest) under a joint torque up to $16\times$ the part's gravity holding torque, with the base held, or with the base free on the floor and the force capped at half of what tips or slides the body (body moves $\leq5\%\,L$). Mounted assets: base held. & \sN & \sN & \sN & \sY{artic} & \sY{artic} & \sY{artic} \\
\specialrule{\lightrulewidth}{1pt}{1pt}
\sgrp{num}{Numerical stability}{} \\
\sid{num}{N1} & Stable simulation & No rollout of the asset hits a fatal error: non-finite state, solver warning, exploding accelerations, or a body thrown on the first step. & \sY{num} & \sY{num} & \sY{num} & \sY{num} & \sY{num} & \sY{num} \\
\specialrule{\lightrulewidth}{1pt}{1pt}
\sgrp{diag}{Diagnostics}{\emph{(recorded, never fail an asset)}} \\
\sid{diag}{D1} & Body is the root & The body is the root link and each joint sits on the link that moves. & \sN & \sN & \sN & \sD & \sD & \sD \\
\sid{diag}{D2} & Opens at the handle & J9 with the force applied at the handle instead of the joint. & \sN & \sN & \sN & \sD & \sD & \sD \\
\sid{diag}{D3} & Collider budget & Hull and vertex counts bounded; at most 255 triangles per hull. & \sD & \sD & \sD & \sD & \sD & \sD \\
\sid{diag}{D4} & Graspable & A floating Robotiq 2F-85 lifts and shakes the part, or pulls its handle ($\leq$8 grasps). & \sD & \sD & \sD & \sD & \sD & \sD \\
\sid{diag}{D5} & Plausible inertia and material & Positive-definite inertia, center of mass inside; one material per part, in-range friction. & \sD & \sD & \sD & \sD & \sD & \sD \\
\sid{diag}{D6} & Bounded energy and contact & Energy bounded at rest and in sweeps; no sinking or tunneling through the floor. & \sD & \sD & \sD & \sD & \sD & \sD \\
\sid{diag}{D7} & Bounded mount load & Peak force on the mount weld while settling $\leq 4\,mg$. & \sN & \sN & \sD & \sN & \sN & \sD \\
\bottomrule
\end{tabular}
\end{table*}

\begin{figure*}[t]
  \centering
  \includegraphics[width=\textwidth]{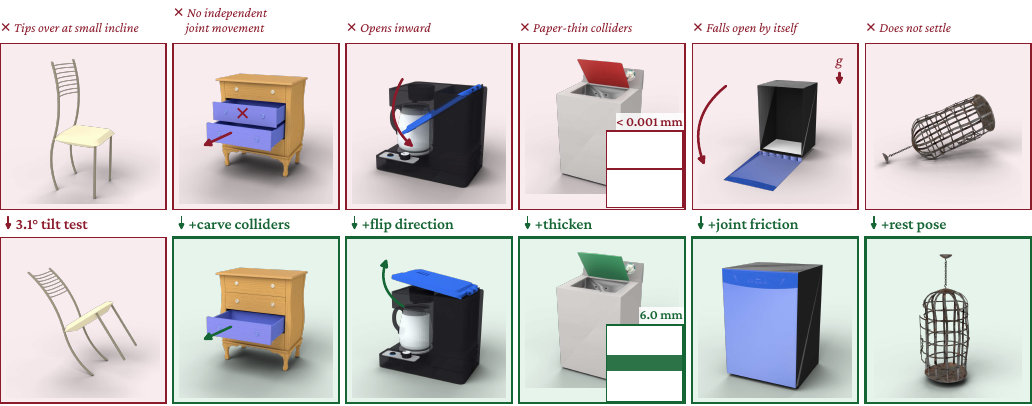}
  \caption{\textbf{Failures caught by our tests, and some refinements.} Each column shows a failing asset (top) and, where we refine it, the refined asset (bottom), as in \cref{fig:spec}. A chair that tips over on a $3.1^\circ$ incline (not refined), a chest whose drawers do not move independently (after re-collidering, only the third drawer opens), a coffee maker whose lid opens inward into its body, a washing-machine lid whose collider is paper-thin (thickened to a 6\,mm slab), a dishwasher door that falls open by itself (held shut by joint friction), and a bird cage that does not settle in its authored pose but stands still in its computed rest pose.}
  \label{fig:supp_spec_examples}
\end{figure*}

\subsection{Interaction profiles}
\label{sec:supp_profiles}
The tests also measure an interaction profile for each verified asset, which describes how a robot can interact with it. All values come from the released model and its test records, in the object's frame in its rest pose, and a value that was not measured is left empty, never set to zero.

\paragraph{Body.} The profile records the asset's size, mass, center-of-mass height and tipping angle, its contact friction, and the narrowest width a gripper must span, taken over the footprint of its colliders at every yaw angle.

\paragraph{Joints.} For each verified joint, it records the joint type, axis, range, rest position and opening direction, the mass of the moving part, and the point where a hand pulls, either the handle or the edge farthest from the axis. Handles are measured on their colliders: width across the bar, how far they stand out from the face, and height above the floor.

\paragraph{Effort to open.} The effort comes from the opening tests (\cref{tab:checks_full}). The torque at the joint grows in steps of a reference torque, the larger of the part's gravity torque at rest and its weight times its distance from the axis, until the part opens. The effort is the interval between the last step that fails and the first that opens it, measured with the asset standing free and, if it does not open that way, with the asset welded in place. A pull at the handle is tested the same way and records whether the asset tips over or slides while it is pulled.

\paragraph{Example.} The smaller nightstand that the matcher keeps for tabletop opening in \cref{fig:supp_robot_gallery} comes from Artiverse. It measures $0.51\times0.43\times0.55$\,m, weighs 26.4\,kg and tips over only when tilted by more than $18.4^\circ$. Its drawer weighs 4.3\,kg and slides out by 0.20\,m. With the nightstand standing free, the drawer opens with a force between 14 and 29\,N, and pulling it does not tip or slide the nightstand. Its handle is 1.4\,cm thick, stands out 3.2\,cm from the front, and sits 0.46\,m above the floor. For the Franka, which can pull with up to 53\,N at the friction of this handle, the matcher divides each required value by the robot's limit. This gives margins of 0.54 for force, 0.17 for the handle and 0.38 for reach, all below 1, so the task is feasible (\cref{sec:supp_taskgen}).

\subsection{Qualitative examples}
\label{sec:supp_spec_examples}
\Cref{fig:supp_spec_examples} shows failures that our tests catch, and how the refinements resolve them.

\section{Refinements}
\label{sec:supp_refine}
When an asset fails a test, \simsure applies a refinement aimed at the cause of the failure and tests the asset again. \Cref{fig:spec} (lower panel) shows examples of the refinements, and \cref{fig:ladder} counts how often each one was applied. The pipeline is the same for every asset. Beyond the colliders, masses and rest pose that every asset gets, a refinement is applied only when a test detects the problem it addresses, such as a thin hull or a part that overlaps the body, and it keeps all parameters within physical bounds.

\paragraph{Colliders and mass.}
The first stage gives every asset that lacks them convex-decomposition colliders per part~\cite{coacd} and a plausible mass, since most sources provide neither. Each part gets one of 19 material classes, such as plywood, steel, glass or plastic: from the source where it declares one, otherwise from a vision-language model that sees four renders of the object with its category, name and part names, and judges what each part is made of. The class sets the part's density and contact friction. The mass is the density times the part's volume, taken as its surface area times the wall thickness of the material, or as its hull volume for solid parts. \Cref{sec:supp_colliders} details how we build and repair colliders.

\paragraph{Rest pose.}
\simsure computes the pose in which each asset is tested and released. For a standing asset that does not settle in its authored pose, it lists the faces of the collider hull on which the center of mass lies inside the support polygon, drops those that turn the authored upright by more than $15^\circ$, and settles up to six of them in MuJoCo, keeping the first that rests. An unposed asset is tested on the hull face with the highest quasi-static probability of landing on it when dropped. A mounted asset keeps its pose and is welded at its mount. A rest pose was needed for a third of the verified assets (\cref{fig:ladder}).

\paragraph{Joint refinements.}
Joint refinements correct a joint's range and direction: a joint whose part moves into the body (test J4) is reversed when the opposite direction is clear, with its axis negated and its range set to the travel in that direction. They also add joint friction so that parts stay where they are put (\cref{sec:supp_opening}), and weld shut the joints that cannot be made to work. For assets with several joints, failing joints are welded at rest while the passing ones stay movable. An asset whose joints all fail is released as rigid, with its welded joints recorded.

\paragraph{Contact friction.}
For 92{,}864 assets, the contact friction of each part is set from its material. The remaining assets keep the friction they were verified with.

\subsection{Refinement results}
\label{sec:supp_refine_results}
\Cref{tab:ladder} gives the share of assets of each source that pass after each cumulative refinement group, as in \cref{fig:datasets}. Over the six sources where we ran every step on its own, colliders and mass let 51\% of assets pass. Re-collidering adds 11 points, and lifts Artiverse from 5\% to 49\%. Joint range and friction add 2 points overall (5 on Artiverse and 15 on PhysX-Mobility). The rest pose adds 16 points, and after welding failing joints, 80\% of assets are verified. Re-collidering resolves 3{,}988 of the 6{,}735 assets whose parts will not open and 3{,}851 of the 5{,}135 assets whose parts open by themselves. A refinement step rarely makes a passing asset fail: thickening, for example, does so for 349 of the 38{,}897 UniPhys-40K assets.

Our refinements raise every source to 67--97\%, including SimReadyCentral, whose own MuJoCo files pass for few of its articulated assets (\cref{sec:supp_specs}).

\begin{table}[t]
\centering
\footnotesize
\setlength{\tabcolsep}{2.2pt}
\caption{\textbf{Share of assets (\%) passing after each cumulative refinement group,} per source as in \cref{fig:datasets}. \emph{As rel.}: the source's own model. Columns before \emph{Rest pose} test the authored pose. \emph{Verified}: after welding failing joints. --: not run as a separate step. \emph{Run step by step}: the six sources where every step was run on its own. \emph{All sources}: over all 145{,}316 assets, where Coll.+mass counts only the assets on which that step was run.}
\resizebox{\columnwidth}{!}{%
\begin{tabular}{@{}l r rrrrrrrr@{}}
\toprule
 & & & & \multicolumn{2}{c}{Re-collidering} & \multicolumn{2}{c}{Joint ref.} & & \\
\cmidrule(lr){5-6}\cmidrule(lr){7-8}
\textbf{Source} & $n$ & As rel. & Coll.+mass & Thicken & Carve & Range & Friction & Rest pose & Verified \\
\midrule
Objaverse rigid & 50{,}683 & 0 & 54 & 55 & 55 & 55 & 55 & 77 & 77 \\
Objaverse articulated & 17{,}796 & 0 & 7 & 17 & 49 & 49 & 57 & 67 & 67 \\
Artiverse & 3{,}543 & 0 & 5 & 5 & 49 & 49 & 54 & 77 & 86 \\
GRScenes & 20{,}899 & 0 & 51 & 53 & 66 & 66 & 67 & 89 & 86 \\
PhysX-Mobility & 1{,}887 & 0 & 13 & 12 & 54 & 57 & 69 & 76 & 85 \\
PhysXVerse & 8{,}023 & 0 & 38 & 39 & 52 & 52 & 56 & 70 & 73 \\
UniPhys-40K & 38{,}897 & 0 & 58 & 62 & 72 & 72 & 75 & 84 & 85 \\
SimReadyCentral & 2{,}575 & 71 & -- & 59 & 66 & 66 & 75 & 88 & 90 \\
Palatial & 1{,}013 & 86 & 70 & 73 & 84 & 84 & 86 & 94 & 97 \\
\midrule
Run step by step & 98{,}001 & 0 & 51 & 54 & 62 & 62 & 64 & 80 & 80 \\
All sources & 145{,}316 & 2 & 36 & & & & & & 80 \\
\bottomrule
\end{tabular}}
\label{tab:ladder}
\end{table}

\subsection{Opening effort}
\label{sec:supp_opening}
The joint-friction refinement sets a friction torque on all but 505 verified joints. For a joint whose moving part is loaded by gravity, it is 1.2 times that load, so the part stays shut but opens with little extra effort. For joints that gravity does not load, such as doors on vertical hinges and drawers, it is set to a small minimum value instead. \Cref{tab:opening_force} shows the resulting effort to start opening. Half of all joints open with less than 6\,N, and 8\% need more than 100\,N, mostly heavy doors such as car doors.

\begin{table}[h]
\centering\small
\caption{\textbf{Effort to start opening each verified joint} after the joint-friction refinement. Effort is joint friction plus gravity load. For a hinge, the force at the free edge is the torque divided by twice the distance of the part's center of mass to the axis; 7{,}859 hinges with the center of mass within 1\,cm of the axis, such as knobs, are excluded.}
\label{tab:opening_force}
\begin{tabular}{@{}l r c c@{}}
\toprule
\textbf{Joints} & \# & Median (N) & $>$100\,N \\
\midrule
Hinges & 20{,}287 & 4.8 & 10\% \\
Slides & 16{,}369 & 8.6 & 4\% \\
\midrule
All & 36{,}656 & 5.9 & 8\% \\
\bottomrule
\end{tabular}
\end{table}

\subsection{Cost}
\label{sec:supp_refine_cost}
Refining and testing one asset takes a median of 4\,s of CPU time (mean 154\,s, driven by a few large articulated meshes), so one run of the pipeline over 100K assets takes 4{,}300 CPU-hours, and 6{,}200 over all 145{,}316 source assets. A run refines and tests each asset in a single pass. Building the release took five runs per asset, one per refinement step on the sources we tested step by step, plus re-tests of 4\% of assets. The MuJoCo tests need no GPU. Only the vision-language model steps use one, about 440 GPU-hours in total for the material, mass, size and rest-type priors (210), the joint review (200) and their renders. Joint authoring is reported separately (\cref{sec:supp_authoring}).

\section{Collidering}
\label{sec:supp_colliders}
\begin{figure*}[t]
  \centering
  \includegraphics[width=\linewidth]{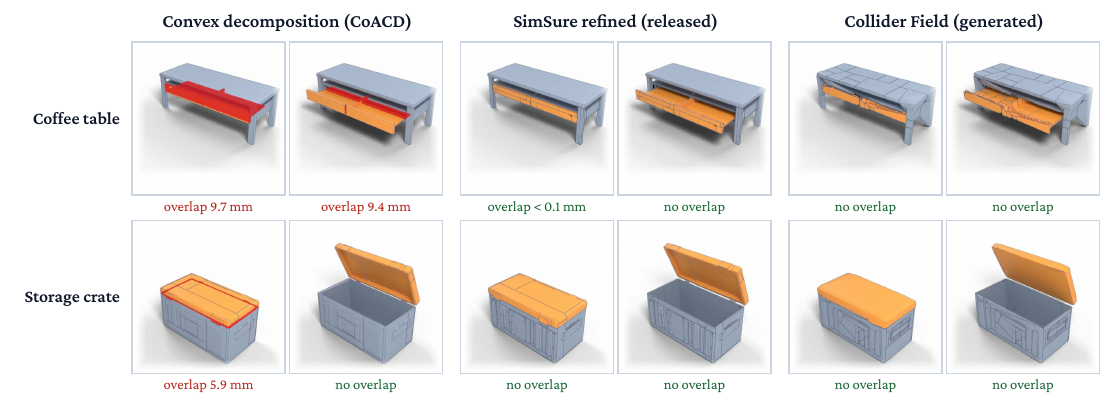}
  \caption{\textbf{Colliders that jam and colliders that work.} Each object closed and open with convex-decomposition colliders (CoACD~\cite{coacd}), our refined colliders, and colliders generated by the \lcfname. Red marks a moving-part hull that overlaps another part, with the deepest overlap below each tile. Convex decomposition overlaps by 5.9--9.7\,mm when closed, which blocks the moving parts.}
  \label{fig:supp_colliders}
\end{figure*}
Most sources provide no colliders, or use the visual mesh as the collider. Colliders decide whether an articulated asset works: a drawer opens only if its colliders and the body's colliders leave room for it to move. \simsure builds colliders in three steps: convex decomposition, thickening and repair against each joint's sweep. \Cref{sec:supp_gen_colliders} shows how our generative model predicts colliders directly.

\paragraph{Convex decomposition.}
CoACD~\cite{coacd} decomposes each part into convex hulls, with a budget of 60\,s per part. On a timeout or crash, a greedy split decomposition in the spirit of V-HACD~\cite{vhacd} and Lien and Amato~\cite{lien_acd} takes over. It splits the piece whose hull holds the deepest empty point, along the axis plane that minimizes the total hull volume. It measures empty space with generalized winding numbers~\cite{gwn,fast_winding}, so it runs on meshes that are not watertight, and it stops when no hull holds empty space deeper than about 0.6\% of the object diagonal, as in CoACD's interior term.

\paragraph{Why decomposition alone jams.}
A decomposition matches the shape of each part, but ignores how the parts move. A hull that bridges the channel of a drawer, or fills the cavity behind a door, blocks the part even when it matches the shape well. Convex decomposition alone therefore raises the share of assets whose parts will not open from 10\% (one convex hull per visual mesh) to 14\%.

\paragraph{Thickening.}
Flat or needle-like hulls are extruded to a 6\,mm slab, since the simulator needs some thickness for reliable contact. This does not change the part's mass.

\paragraph{Repair against the joint's sweep.}
We re-decompose the body parts in the moving part's path, with its swept volume as protected free space, as NavACD~\cite{navacd} protects navigable space. We then carve the moving part's hulls clear of the body over the joint range, with 1.5\,mm clearance, the clearance step of print-in-place articulated fabrication~\cite{cali_print,bacher_fab}. A carve is kept only if at least 85\% of the part's visual surface stays covered. Otherwise, the body's colliders give way instead, losing at most 2\% of their coverage, except where they cover a wall that is present in the visual mesh. A static test confirms that no collider fills the cavity that the joint opens, and the simulation tests check every result. \Cref{fig:supp_colliders} shows two examples. Repairing colliders against a joint's swept volume complements these decomposition methods, which treat each part on its own.

\paragraph{Effect.}
On 175 objects that opened only with contact turned off, decomposition alone opens 4.6\%, carving raises this to 59--66\%, and re-decomposing the body to 69\%, while halving the cavity volume that colliders fill. On the full sources, re-collidering adds 10{,}320 passing assets (\cref{tab:ladder}). Other collider types, such as primitives, a single convex hull per part, learned decompositions, sphere sets, signed distance fields and hydroelastic contact, also ignore the motion of the parts. For articulated objects, colliders must be repaired against each joint's sweep and checked in simulation.

\subsection{Generated colliders}
\label{sec:supp_gen_colliders}
Our generative model predicts colliders as the \lcfname, carried by the texture channels of the frozen TRELLIS.2 decoder (\cref{sec:supp_fields}). For each part, every surface voxel stores which convex region it belongs to, how far its collider extends past the visual surface (the hull offset), and whether any collider covers it. Region labels use 8 colors, reused across regions that do not touch, so the number of regions is not capped. Training targets come from our released colliders, merged into about 16 regions per part without ever covering another part.

\paragraph{From field to colliders.}
We decode the colors and clean the labels with a neighbor majority vote, after which small regions merge into a neighbor. Each voxel center is pushed by its hull offset along the surface normal, in both directions, since normals on open meshes are unreliable. The convex hull of each region's points is one collider. A hull that cuts into another part is split in two until it clears it, and every hull is checked against the other parts at every step of each joint's motion, so that no hull blocks a moving part. Generated colliders skip convex decomposition, which takes 94\% of our pipeline's time.

\paragraph{Results.}
\Cref{tab:collider_fidelity} compares colliders on ground-truth shapes and joints. One hull per part and plain convex decomposition cover the whole surface, but their hulls cut into a neighboring part on almost every object. To isolate the colliders, we count the objects that pass our tests after every other refinement (mass, friction, joints and rest pose): only 3 and 4 of 50 objects pass with these colliders as given, and 28 and 35 after our re-collidering. Our refinement removes most of these overlaps, and 38 objects pass with the refined colliders. The \lcfname uses about half as many hulls as the refined colliders, covers nearly as much of the surface, and never overlaps a neighboring part, at rest or in motion. With its colliders as generated, 29 of 50 objects pass, and 35 after our re-collidering.
On the 850 test objects generated from an image alone (\cref{tab:gen}), 45\% of our outputs pass our tests with their own colliders, and 42\% given the ground-truth parts. The baselines predict no colliders, so MuJoCo builds convex hulls of their visual meshes, with which only 1--5\% of their outputs pass (PhysX-Omni 5\%, PhysForge 2\%, URDF-Anything+ 1\%, UniPhysGen 4\%). Trained on UniPhys-40K, our model passes with its own colliders on 36\%.

\begin{table}[h]
\centering\small
\caption{\textbf{Colliders from each step and from our generative model} on 50 held-out objects with ground-truth shapes and joints. \emph{Hulls}: per part (median). \emph{Cover}: share of the visual surface within 2 voxels of a hull. \emph{Overlap}: objects whose hulls cut into a neighboring part, at rest or in motion. \emph{Pass}: objects that pass our tests after all other refinements (mass, friction, joints, rest pose), with the colliders as given (\emph{As given}) or after our re-collidering (\emph{Re-coll.}).}
\label{tab:collider_fidelity}
\resizebox{\linewidth}{!}{%
\begin{tabular}{@{}l cc cc cc@{}}
\toprule
\textbf{Colliders} & Hulls & Cover$\uparrow$ & \multicolumn{2}{c}{Overlap$\downarrow$} & \multicolumn{2}{c}{\textbf{Pass (of 50)}$\uparrow$} \\
\cmidrule(lr){4-5}\cmidrule(l){6-7}
 & & & Rest & Motion & As given & Re-coll. \\
\midrule
One hull per part & 1 & 1.000 & 43 & 42 & 3 & 28 \\
Convex decomp.~\cite{coacd} & 21 & 1.000 & 47 & 48 & 4 & 35 \\
\oursrow Refined (\simsure) & 52 & .995 & 6 & 10 & 38 & 40 \\
\oursrow \lcfname & 28.5 & .985 & 0 & 0 & 29 & 35 \\
\bottomrule
\end{tabular}}
\end{table}

\section{Joint authoring and plausibility review}
\label{sec:supp_authoring}

\subsection{Joint authoring}
Many Objaverse objects that could articulate, such as cabinets, chests and appliances, are modeled as a single rigid piece. \simsure authors their missing joints with an agent. A vision-language model (Qwen3.8) first screens multi-view renders of each object. Of 98{,}940 screened Objaverse objects, it routes 46{,}369 likely articulated objects to authoring, keeps 36{,}739 as rigid and rejects 15{,}832, such as scenes, characters and fragments.

\paragraph{Parts.}
Parts come from the scene graph of the object's file, with no learned segmenter. Fused nodes are split into connected pieces, and tiny pieces merge into a neighbor, for at most 16 parts.

\paragraph{Agent loop.}
The agent, Qwen3.8 served locally, sees six textured views of the object, a gallery of its parts in distinct colors with labels, and a table of measured part sizes, contacts, contact patches and hinge edges. A geometric tool proposes axis and pivot candidates from 11 mechanism templates, such as a side-hinged door, a lid, a drawer slide or a knob. The agent builds a joint and gets back a MuJoCo model, a geometric verdict that refuses inward opening, two physics probes and keyframe renders, and revises its proposal (median 10 turns). It acts only through tools: a Python sandbox with helper functions for part meshes, boxes and measurements, a tool that proposes candidate axes, a tool that builds and tests a joint, and a submit tool. Its prompt asks it to decide the moving parts, build one to three hypotheses, check the keyframes once and submit, and to add a joint only when it is confident, since a missing joint costs less than a wrong one. It has 12 turns, plus 4 after each rejection by the in-loop reviewer. It outputs the type, axis, pivot and range of each joint, with its moving parts and parent, and may author several joints per object. Opus~5.5 uses the same tools when it re-authors an object, without seeing the earlier attempt.

\paragraph{Review by a different model.}
No model reviews its own joints. Opus~5.5 reviews each joint in the loop from a sheet of renders of its sweep, and must name the moving part and pass three criteria with confidence of at least 4 out of 5. GPT~6.1 Sol then reviews every kept joint again from other cameras and see-through close-ups with the measured penetration, and sends doubtful objects back, which Opus~5.5 re-authors under GPT~6.1 Sol's review.

\paragraph{Results.}
Of 21{,}125 objects kept by the first review, 17{,}851 are accepted with 25{,}826 joints, and 3{,}274 are rejected: 1{,}565 objects are unusable, 1{,}300 have nothing that should move, and 409 have rejected joints. Accepted joints then go through the same behavior tests as any other asset, which 11{,}989 objects pass. In a hand audit of 30 final objects, 25 are correct, none is wrong and 5 are unclear.

\paragraph{Cost.}
Joint authoring took about 1{,}000 GPU-hours of the local vision-language model on H100 GPUs, about \$5K of Opus~5.5 at list price (\$3.1K for reviews and \$2.1K for re-authoring 7{,}303 objects), over 11 days. The GPT~6.1 Sol reviews took 48{,}505 calls with about 402M input tokens, of which 161M were cached, and 19.3M output tokens, about 13--16\,s per call.

\subsection{Joint plausibility review}
\label{sec:supp_review}
Physics tests check that a joint moves cleanly, not that it is the right joint: a lid hinged on the wrong edge, or a fragment that moves, passes them. For every movable joint, we render the moving part swept over its range, with a close-up for small parts, and the object in its own colors. Two independent judges (Opus~5.5 and GPT~6.1 Sol), blind to the authored joint, name the moving and the still part and say whether the part moves in reality, moves the right way and stays clear of the body. A joint that passes the physics tests counts unless both judges reject it; a joint that both reject is flagged and not counted.

\section{Dataset}
\label{sec:supp_dataset}
\begin{figure*}[t]
  \centering
  \includegraphics[width=\textwidth]{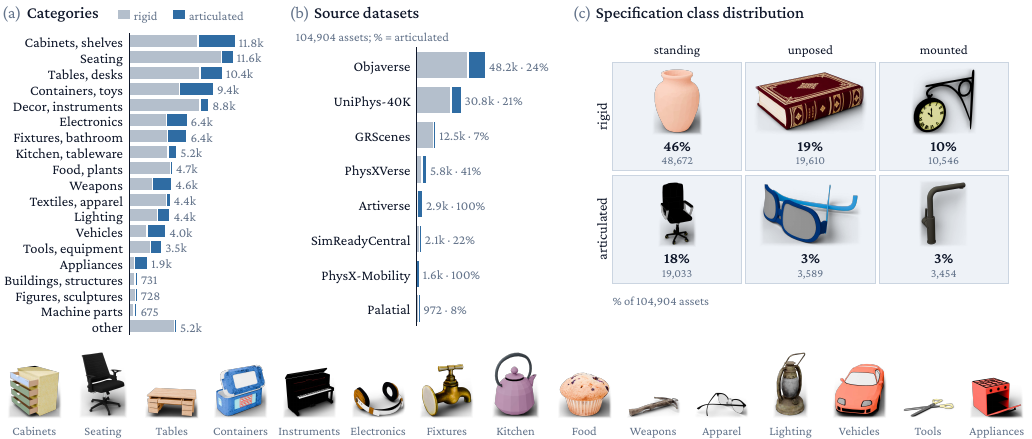}
  \caption{\textbf{What is in \ssdatashort.} (a)~Assets per category group, split by movement type. We group the 4{,}035 category labels of the sources into 18 groups. A VLM assigns a group to labels that match none and to Objaverse rigid assets without a label, unless LVIS or Sketchfab tags give one. (b)~Assets per source dataset and the share that is articulated. (c)~Specification class distribution: rest type $\times$ movement type. All panels cover the 104{,}904 released assets.}
  \label{fig:dataset_stats}
\end{figure*}
\Cref{fig:dataset_stats} shows the categories, sources and specification classes of \ssdatashort. It contains 26{,}076 articulated assets with 45{,}020 movable joints, 64\% of them revolute and 36\% prismatic. Category labels come from each source, with 4{,}035 distinct labels. Assets are deduplicated across sources, keeping articulated assets first and then the source of higher quality. Objaverse objects with authored joints add 11{,}500 verified articulated assets (\cref{sec:supp_authoring}).

\paragraph{License.}

\section{Specification accuracy}
\label{sec:supp_specs}

\paragraph{Protocol.}
We sample 200 assets, stratified over specification class and over which method passes them (ours, SimReady, the PhysX-Bench judge), with a fixed seed. For the 92 assets with a measured failure, such as broken meshes, parts that overlap at rest, assets that do not settle or that tip over, or parts that open by themselves, will not open, or move together, the simulator reference is available to the human judges. For the other 108 assets, human judges label each as pass or fail from renders, simulation clips and the simulation trace, with our test definitions at hand, and label the one unsure case as a fail. \Cref{tab:specs} in the main paper gives the results.

\begin{figure*}[t]
  \centering
  \includegraphics[width=\linewidth]{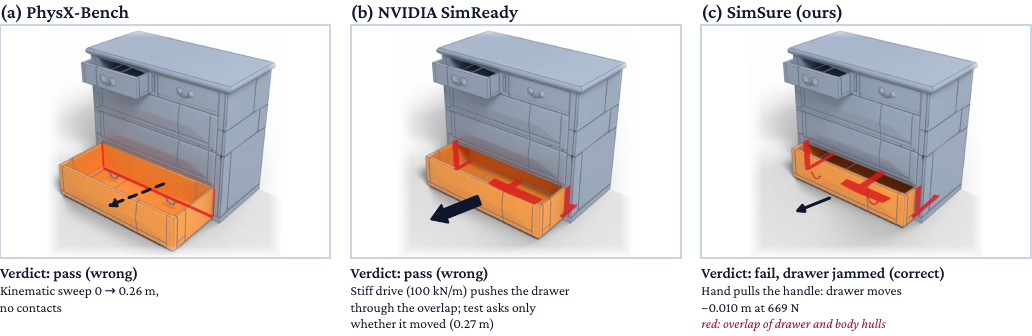}
  \caption{\textbf{One drawer under three specifications.} The colliders of this Artiverse chest's bottom drawer overlap the body at rest (red). PhysX-Bench sweeps the joint through its range without contacts and passes it. NVIDIA SimReady drives the joint with a stiff position drive, which pushes the drawer 0.27\,m through the overlap, and passes it because the drawer moved. \simsure pulls the handle with a plausible force and correctly detects the jam.}
  \label{fig:supp_spec_compare}
\end{figure*}

\paragraph{What the other benchmarks miss.}
Half of the assets that pass SimReady's tests fail ours (492 of 1{,}028), mostly because parts will not open or open by themselves (240) or meshes are broken (64). Both benchmarks leave out opening under a bounded force with gravity on, staying shut, and tipping. Neither tests whether parts collide while a joint moves. PhysX-Bench sweeps the joint without contacts, and SimReady's joint test drives the part with a stiff position drive and passes it if the part moves at all, so a drawer whose colliders overlap the body passes both (\cref{fig:supp_spec_compare}). SimReady also fails 355 assets that pass ours, mostly on its slope test. 198 of them fall through its $45^\circ$ ramp, which is a single quad of zero thickness (a 2\,m slab under the same plane removes these failures), and 81 are reported as sinking into the floor. This test uses the axis-aligned bounding box of the object, which for a rotated object can reach below the floor even when the mesh does not: of 242 such reports, only 3 have the mesh more than 0.1\,m below the floor. NVIDIA's own MuJoCo files for SimReadyCentral pass for 91\% of its rigid assets, but with their convex-hull colliders, 78\% of all 643 articulated assets have parts that overlap at rest, and in 20\%, parts with no joint between them overlap.

Both benchmarks are given the same model of each asset, in which one joint moves at a time while the others are locked. Rendered videos also hide wrong joints: of 200 correct hinged openings mirrored to open inward, Qwen3.8 calls 78\% of the inward ones correct. Many failures look fine in a render, such as doors that open by themselves because of a wrong part mass, or that jam on colliders that fill their cavity.

\paragraph{Where our tests err.}
Of our 12 false passes, 6 have floating or disconnected parts, or more than one object, which our tests missed.

\section{Image-to-3D generation}
\label{sec:supp_gen}

\subsection{Model, \iafname and \lcfname}
\label{sec:supp_fields}
\paragraph{Layout model.}
The layout model is Qwen2.5-VL-7B~\cite{qwen25vl} fine-tuned with LoRA (rank 64), with the base model and the vision tower frozen. It reads the image and the object's $64^3$ occupancy voxels through a voxel encoder initialized from OmniPart~\cite{omnipart}. It writes each part box as six quantized tokens, and the physical properties as discrete tokens: the object's height, and each part's mass bin and material (one of 12 classes). It takes the image alone, without the 2D part mask that PhysForge and OmniPart take, which would give away the number of parts. We decode with constraints: at every step, a grammar lets through only the tokens that keep the output well formed, such as six box coordinates with each maximum no smaller than its minimum, then a parent and a joint type for each part, with exactly one fixed root part. A parent that points past the last decoded part or closes a cycle is then re-attached to the root, so the parts always form a tree. \Cref{tab:stage1_protocol} compares this with PhysForge's protocol, which decodes freely and gives the model the 2D part mask. From the image alone, decoding freely changes every score by at most 0.006, and a malformed output then counts as wrong.

\begin{table}[h]
\centering\small
\caption{\textbf{Our layout model under PhysForge's protocol} on the 850 test objects. A malformed free output counts as wrong (2 and 11 of 850). With the part mask, \emph{Parts} is not scored.}
\label{tab:stage1_protocol}
\resizebox{\linewidth}{!}{%
\begin{tabular}{@{}ll cccc cc@{}}
\toprule
\textbf{Input} & \textbf{Decoding} & Parts$\uparrow$ & Box IoU$\uparrow$ & Type$\uparrow$ & Parent$\uparrow$ & Mass err.$\downarrow$ & Material$\uparrow$ \\
\midrule
\oursrow Image & Constrained (ours) & .668 & .526 & .876 & .928 & .601 & .693 \\
Image & Free & .668 & .525 & .873 & .924 & .600 & .690 \\
Image + part mask & Constrained & -- & .521 & .872 & .921 & .552 & .715 \\
Image + part mask & Free & -- & .518 & .856 & .908 & .550 & .715 \\
\bottomrule
\end{tabular}}
\end{table}

\paragraph{\iafname.}
For each surface voxel of a moving part, the field stores its displacement $d$ when the part turns by $\theta/k$, with $k=\lceil\theta/90^\circ\rceil$, so that no stored turn exceeds $90^\circ$ and a $180^\circ$ hinge stays unambiguous. The field is written into the texture attributes that the TRELLIS.2 texture decoder already outputs: base color $=0.5+\tanh(d/0.3)/2$ and metallic $=k/4$. A sliding part stores its unit direction in the base color and its length in the roughness. Fixed parts are gray. The frozen decoder carries this field, so no new decoder is trained.

\paragraph{From field to joint.}
The joint type and the parent come from the layout. For a hinge, we invert the color code to get $d$ per voxel and fit a rigid motion that maps the voxel centers $x$ to $x+d$, with a weighted Kabsch fit re-weighted six times with robust Cauchy weights, so that stray voxels at part borders do not pull the fit. The rotation axis gives the joint axis, the fitted angle times the median $k$ gives the range $[0,\theta]$, and the pivot is the point on the axis closest to the center of the part's box. For a slide, the robust mean of the decoded direction and length gives the axis and the range.

\paragraph{\lcfname.}
The same texture route carries the colliders, which \cref{sec:supp_gen_colliders} details.

\paragraph{Given layout.}
The layout (part boxes, joint types and parents) can also be given as input. This conditions generation on the kinematics a user wants, \eg a car with two doors or with four.

\paragraph{Part generator.}
The second stage generates the shape of each part together with the \iafname and the \lcfname. It is the 1.3B-parameter image-conditioned latent flow transformer of TRELLIS.2 (30 blocks, width 1536, DINOv3 image features), fully fine-tuned, with its input widened to 97 channels per voxel: the shape latent, the \iafname, a score channel and 32 collider channels. Five learned tokens per part also predict the joint type, axis, pivot and range, and the joint range is read from these tokens.

\paragraph{Training.}
Both stages train on the articulated objects of \ssdatashort (22{,}127 objects), without the validation objects. The layout model trains for 3{,}885 steps at learning rate $2\times10^{-4}$ and a 2{,}590-step continuation at $5\times10^{-5}$ (batch 16, cosine decay) on two GPUs, the first run in 29 hours. The part generator trains for about 58K steps from the TRELLIS.2 weights (batch 16, AdamW, learning rate $10^{-4}$, then $5\times10^{-5}$) on four GH200 GPUs, at about 6\,s per step.

\begin{figure*}[t]
  \centering
  \includegraphics[width=\textwidth]{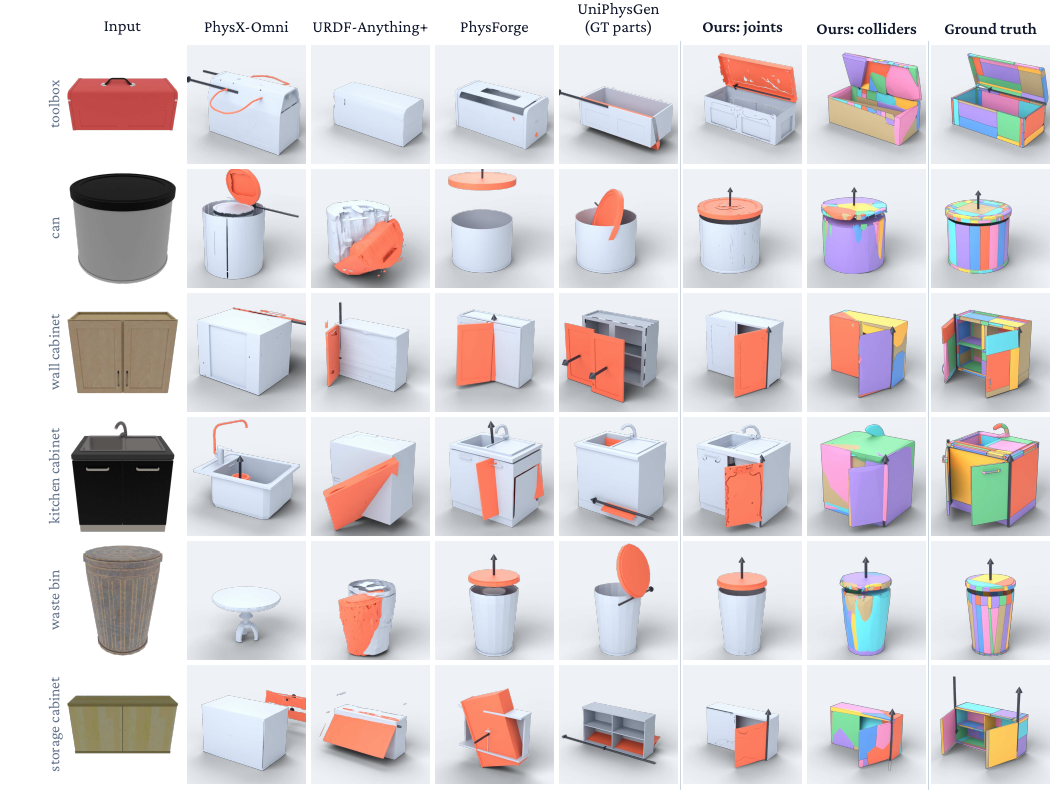}
  \caption{\textbf{Image-to-3D generation examples.} For each input image, the outputs of PhysX-Omni, URDF-Anything+, PhysForge, UniPhysGen (given the ground-truth parts), ours, and the ground truth, opened along their joints. Ours and the ground truth are shown with colliders, one color per convex collider.}
  \label{fig:supp_gen_gallery}
\end{figure*}

\subsection{Metrics, test set and baselines}
\label{sec:supp_gen_metrics}
\paragraph{Matching parts.}
Predicted parts are matched one-to-one to ground-truth parts by Hungarian assignment on the overlap of their surface voxels. Prior work often pairs parts by the nearest box~\cite{omnipart}. A predicted part without a match counts as wrong, and so does a ground-truth part that a method does not predict: its material is wrong, and its mass gets the error of always predicting the median training mass. Otherwise a method could score well by predicting only the parts it is sure of.

\paragraph{Physical properties.}
Our layout model predicts a mass bin and a material class for each part, and our mass labels are the material's density times the part's volume. PhysForge predicts a material and a mass per part. PhysX-Omni and UniPhysGen predict a material and a density, and UniPhysGen also a friction. For these two, the mass is the predicted density times the part's volume, voxelized at $64^3$ and filled. This volume step alone gives a $|\log_{10}|$ mass error of 0.46 even with the true density (219 parts), so most of UniPhysGen's mass error (0.56) comes from it, and its density error alone is 0.42 (PhysX-Omni: 0.25). URDF-Anything+ predicts no physical properties.

\paragraph{Joints.}
A joint is right when its axis is within $10^\circ$, its pivot within 0.1 of the part's size, and its range within $20^\circ$ for a hinge or 0.1 of the travel for a slide. Joint accuracy is the share of objects whose every joint is right. Motion error is the median error of each part's predicted motion, relative to the part's size. Both joint metrics accept a hinge mirrored on a mirror-symmetric part.

\label{sec:supp_gen_baselines}
\paragraph{Test set.}
The 850 test objects are held-out articulated objects from \ssdatashort, drawn from every source across 121 categories for diversity, with 137 from the two hardest sources, SimReadyCentral and Palatial. Two vision-language model judges check each joint. We remove from training every object within Chamfer distance 0.015 of a test object (4{,}460 objects), and no test object has a UniPhys-40K counterpart, since UniPhysGen's released weights saw all of UniPhys-40K.

\paragraph{Baselines.}
PhysX-Omni is the released model. PhysForge is not released, so we implement it on the released code of OmniPart~\cite{omnipart}, which comes from the same group, and train it on \ssdatashort. Its part boxes come from OmniPart's pipeline on SAM~\cite{sam} image masks, and its joint types, parents, masses and materials from our layout model, matched by box. A box without a match becomes a fixed part. UniPhysGen requires the ground-truth parts as input, so it is compared only in that setting.

\paragraph{URDF-Anything+.}
We run the released weights on the image alone, with 3 seeds, and decimate its meshes to at most 100k faces after the model runs. We score its continuous joint axis, because its URDF writer snaps the axis to the nearest coordinate axis and drops the sign. Its metric size comes from the ground-truth normalization, as for PhysForge. It predicts a revolute joint for about 98\% of links, so most prismatic joints get the wrong type.

\paragraph{Joint-token ablation.}
The joint-token ablation uses the same part generator and training data, but zeroes the \iafname in its input, so each joint comes only from the five learned tokens of its part, which predict the joint type and eight continuous values for axis, pivot and range. It predicts no colliders.

\paragraph{Training-data ablation.}
Training both stages on UniPhys-40K instead of \ssdatashort also lowers the share of objects with the right number of parts from 67\% to 56\%. For 48 of the 850 test objects, the layout model trained on UniPhys-40K predicts more than the 50 parts the generator allows, and these count as failures.

\subsection{Qualitative examples}
\Cref{fig:supp_gen_gallery} shows more generated assets from our model and the baselines.

\section{Robot task generation}
\label{sec:supp_taskgen}
\begin{figure*}[t]
  \centering
  \includegraphics[width=\textwidth]{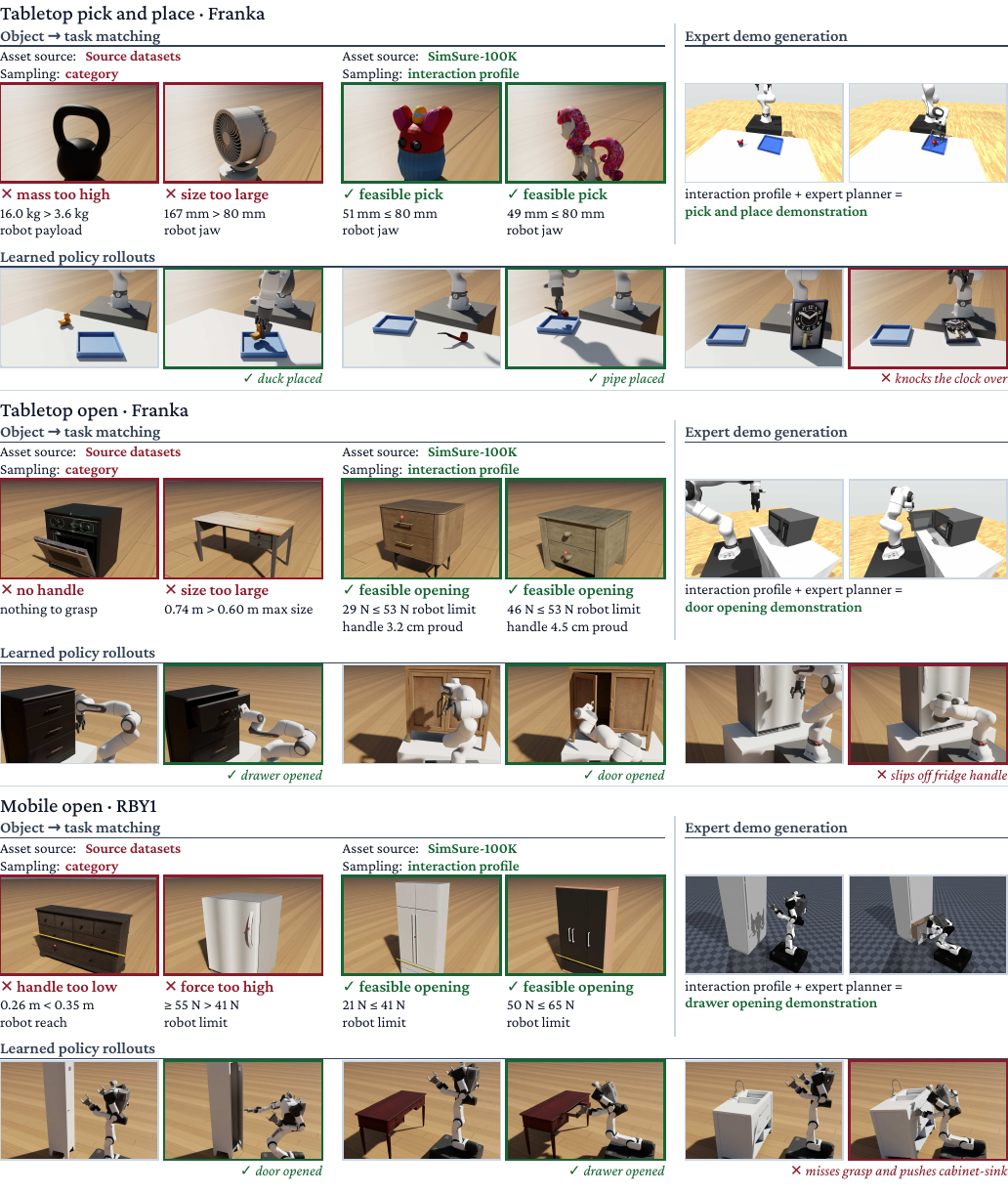}
  \caption{\textbf{Robot task generation examples.} For each task, \emph{object$\to$task matching:} objects sampled by category from the source datasets that the matcher rejects and objects it keeps from \ssdatashort by their interaction profile, with the deciding value against the robot's limit at the object's friction; \emph{expert demo generation:} the demonstration that the expert planner produces from the interaction profile; \emph{learned policy rollouts:} two successes and one failure of our policy (episode start and end).}
  \label{fig:supp_robot_gallery}
\end{figure*}

\paragraph{Robot capabilities.}
Each robot is described by a capability card measured in simulation: the widest box its gripper holds reliably, the heaviest box it lifts, the force it can pull with before a handle slips from its fingers, and its reach. Payload and pulling force depend on how well the gripper holds, so the card gives them at two friction coefficients and interpolates or extrapolates linearly to the object's friction. For the Franka with a Robotiq 2F-85 gripper, the jaw holds up to 8\,cm, the payload is 6.0\,kg at friction 1.0 and 3.0\,kg at 0.5, and the pulling force is 92\,N and 44\,N. For the RBY1, they are 8.5\,cm, 5.0 and 2.5\,kg, and 119\,N and 51\,N.

\paragraph{Matching.}
For each object and robot, the matcher computes dimensionless margins, with 1.0 at the robot's limit. For pick and place, it compares the object's narrowest graspable width with the jaw and its mass with the payload at the object's lowest friction. For opening, it compares the handle width with the jaw, the force to open with the pulling force, and the height of the handle with the robot's reach. For tabletop tasks, the object's largest extent must also fit the table cell (0.6\,m for tabletop opening). The force to open is the effort interval from the interaction profile, turned into a force at the handle for hinges. An object is feasible when every margin is known and at most 1. It is infeasible when a margin exceeds 1, where for force the whole interval must exceed it, or when it has no usable handle, and uncertain when the force interval straddles 1. Only feasible objects become tasks, ordered from easy to hard. An object whose force to open is too high when standing free can be fixed to the table.

\paragraph{Metrics.}
A task is physically feasible when a grasp exists, the robot reaches it and, for pick and place, the mass is within the payload. Expert-doable is the share of expert tries that succeed. Policies are tested on 30 held-out objects with 10 episodes each. Pick and place succeeds when the object lies on the tray, tabletop opening when the part opens at least 15\% of its range, and mobile opening when the part stays at least 40\% open for 0.5\,s after the gripper lets go, with the body tilted by at most $10^\circ$ and moved by at most 0.1\,m. At test time, each predicted action is interpolated over $k$ control steps, with $k{=}4$ for the Franka and $k{=}8$ for the RBY1, for all object pools. Confidence intervals come from a bootstrap over test objects.

\paragraph{Policy.}
Every object pool trains the same policy, a diffusion transformer (LeRobot multi-task DiT, 6 layers, width 512, 8 heads) with DDIM, using 100 training and 10 inference steps. A CLIP ViT-B/16~\cite{clip}, shared across cameras and fine-tuned at $0.1\times$ the learning rate, encodes each image, and the frozen CLIP text encoder encodes the instruction. The policy sees two observation steps and predicts 16 actions at 15\,Hz: joint and end-effector targets with a binary gripper for the Franka, and base, torso and arm targets with a binary gripper for the RBY1. Pick and place uses a wrist camera and two exterior cameras placed anew in each episode, tabletop opening a wrist camera and one fixed exterior camera, and mobile opening the head, wrist and a base-mounted camera, with randomized lighting and textures. For the opening tasks, a marker on the target handle in every image shows which part to open. Each policy trains for 80K steps with batch size 32 and Adam (learning rate $10^{-4}$, cosine decay) on one GPU, in 8--14 hours.

\paragraph{Expert planners.}
Our experts build on the planners of MolmoBot~\cite{molmobot}. Pick and place uses its planner unchanged. For tabletop opening, the hand pulls a drawer along its joint axis and swings a door along its hinge arc, through waypoints every $10^\circ$ checked by inverse kinematics, where the original plan moves in a straight line to a third of the arc. The hand also grasps 1\,cm deeper on the handle and closes the gripper more slowly, which raises the success of tries on hinged doors from 56\% to 67\%. For the RBY1, we implement a mobile opener that moves the base, torso and arm together. When a finger misses the handle, it re-grasps sideways and deeper, and when it loses its grip during the pull, it grasps the handle again where it now is. It stops pulling at about half the travel, so that free-standing furniture is not dragged or tipped over. Compared with its first version, this doubles its success on hinged doors (29 against 15 of 60 tries).

\paragraph{Demonstrations.}
Each pool gets 300 objects $\times$ 20 expert tries, and every successful try is kept.

\paragraph{Results.}
For tabletop pick and place, our policy completes 45\% of test episodes (95\% CI 36--54) and grasps the object in 64\%, against 23\% and 38\% for UniPhys-40K. Our assets drawn by category reach 23\% (95\% CI 16--30), and our assets with only the number of objects and demonstrations of UniPhys-40K reach 32\% (95\% CI 24--40). For tabletop opening, all policies grasp the handle in most episodes (86--93\%), but few complete the pull. Ours opens the part in 18\% of test episodes (95\% CI 13--24), against 9\% and 3\%, and a full opening stays rare (7\%, 3\% and 0\%). For mobile opening, our policy opens the door or drawer in 11\% of test episodes (95\% CI 5--19), against 4\% for our assets drawn by category and 5\% for UniPhys-40K. In mobile opening, most failures come when the arm must rotate fully to turn the gripper by about $180^\circ$, which is hard for the policy and for the scripted expert.

\subsection{Qualitative examples}
\Cref{fig:supp_robot_gallery} shows, for each task, objects that the matcher rejects and keeps, an expert demonstration, and rollouts of our policy.

\end{document}